\documentclass[letterpaper]{article} 
\usepackage[preprint]{aaai2027} 
\usepackage[hyphens]{url} 
\usepackage{graphicx} 
\usepackage{booktabs}
\usepackage{array}
\usepackage{longtable}
\usepackage{tabularx}
\usepackage{natbib} 
\usepackage{caption} 
\usepackage{amsmath}
\usepackage{amssymb}
\usepackage{placeins}
\usepackage{tikz}
\usetikzlibrary{arrows.meta}
\definecolor{phInk}{HTML}{24313D}
\definecolor{phMuted}{HTML}{5F6B76}
\definecolor{phLine}{HTML}{3D4A56}
\definecolor{phNeg}{HTML}{005A8D}
\definecolor{phNegLight}{HTML}{E7F0F7}
\definecolor{phPos}{HTML}{9C3B00}
\definecolor{phPosLight}{HTML}{F7EFE7}
\definecolor{phBanner}{HTML}{F1F3F5}
\definecolor{phBlue}{HTML}{0072B2}
\definecolor{phBlueDark}{HTML}{005A8E}
\definecolor{phBlueLight}{HTML}{EAF4FA}
\definecolor{phGreen}{HTML}{009E73}
\definecolor{phGreenDark}{HTML}{007858}
\definecolor{phGreenLight}{HTML}{EAF7F2}
\definecolor{phPurple}{HTML}{8B5AA5}
\definecolor{phPurpleDark}{HTML}{6D447F}
\definecolor{phPurpleLight}{HTML}{F4EDF6}
\definecolor{phTrue}{HTML}{2C7A5A}
\definecolor{phFalse}{HTML}{B24C3D}
\newcommand{\PageIDDeltaPP}{-1.1}
\newcommand{\PageDevDeltaPP}{-0.6}
\newcommand{\PageTestDeltaPP}{-1.7}

\newcommand{\SemanticSensitivityDeltaPP}{-4.4}
\newcommand{\InnerFourIDDeltaPP}{-0.8}
\newcommand{\InnerFourDevDeltaPP}{-0.4}
\newcommand{\InnerFourTestDeltaPP}{1.6}

\newcommand{\PageTestDeltaPPTwo}{-1.74}
\newcommand{\InnerFourTestDeltaPPTwo}{1.56}

\newcommand{\CRPageTestCILow}{-2.31}
\newcommand{\CRPageTestCIHigh}{-1.21}
\newcommand{\CRInnerFourTestCILow}{0.87}
\newcommand{\CRInnerFourTestCIHigh}{2.25}

\newcommand{\CRLlamaIDTestAUC}{+0.9}
\newcommand{\CRLlamaIDTestAUCCI}{[+0.5, +1.3]}

\newcommand{\CRLlamaIDTestBaseAUC}{0.921}
\newcommand{\CRLlamaIDTestBaseBAcc}{0.832}

\newcommand{\CRQwenIDTestAUC}{-0.6}
\newcommand{\CRQwenIDTestAUCCI}{[-1.1, -0.2]}

\newcommand{\CRQwenIDTestBaseAUC}{0.907}
\newcommand{\CRQwenIDTestBaseBAcc}{0.822}

\newcommand{\CRIDPromptBAccRange}{+1.5 to +2.1}
\newcommand{\CRIDPromptAUCRange}{+1.2 to +1.8}
\newcommand{\CRTestBAccDropRange}{1.6--2.5}
\newcommand{\CRTestPPRBase}{56--58\%}
\newcommand{\CRTestPPRFull}{64--65\%}

\title{Probe Hygiene: Same Hidden States, Opposite Probe Conclusions}

\author{
    Liming Liu
}
\affiliations{
    Northeastern University, Shenyang, China\\
    liuliming@stumail.neu.edu.cn
}

\begin{document}
\maketitle

\begin{abstract}
Linear probes are widely used to argue that a language model's hidden states encode a target property. This inference treats a favorable held-out score as a property of the hidden states, but the score also depends on the evaluation pipeline around them. We define \emph{probe conclusion multiplicity} as the ability of defensible pipelines to reach opposing conclusions from the same hidden states, and introduce \textbf{Probe Hygiene}, a three-stage audit based on paired prompt interventions, nested configuration selection, and strong text- and output-based baselines. We apply it to controlled reasoning tasks, TruthfulQA, and claim-only FEVER. Paired interventions reduce planted-shortcut accuracy from 0.76--0.97 to at most 0.009, exposing shortcuts that semantic grouping misses. On FEVER with Llama-3.1-8B, the inner validation rule alone decides whether selecting probes on shifted prompts helps on an unseen prompt ($-1.74$ vs.\ $+1.56$ points on identical outer folds); the gain rests on near-tied validation scores, comes with lower AUROC, and averages under half a point over five other fold assignments. Readout choice can likewise flip the sign of a shift-selection effect, and with fully nested stacking, activations add at most 0.9 AUROC points over output-based baselines on an unseen prompt. Our results motivate reporting probe conclusions together with the pipeline choices they depend on, organized by a graded claim ladder.
\end{abstract}

\begin{links}
    \link{Code}{https://github.com/keepkeen/probe-hygiene}
\end{links}

\section{Introduction}

The standard workflow for linear probing is elegant in its simplicity: extract hidden states from a frozen language model, fit a lightweight classifier, and---if held-out accuracy clears a threshold---conclude that the model internally represents the property of interest. This procedure anchors work on linguistic encoding \citep{belinkov2022probing}, truthfulness geometry and steering \citep{marks2023geometry,li2023iti}, deception and safety monitoring \citep{goldowskydill2025deception,mckenzie2025highstakes}, and factual-confidence estimation \citep{mahaut2024factual}. The elegance, however, conceals a consequential problem: the conclusion depends not only on what the hidden states contain, but on how the evaluation was assembled.

This conclusion is harder to earn than it appears. A probe does not need to recover semantic content; it needs only to find any feature that correlates with the label under the training distribution.

\begin{figure}[!t]
\centering
\begin{tikzpicture}[
  x=1mm, y=1mm,
  phcard/.style={draw=phLine, line width=0.5pt, rounded corners=1.1mm, fill=white},
  phtint/.style={rounded corners=0.9mm, draw=none},
  phflow/.style={-{Stealth[length=1.6mm, width=1.4mm]}, draw=phLine, line width=0.5pt},
]

\node[phcard, line width=0.7pt, draw=phInk,
      minimum width=54mm, minimum height=9.8mm] (src) at (0,0) {};
\node[align=center, font=\small\bfseries, anchor=north] at ([yshift=-1.5mm]src.north)
  {SAME HIDDEN STATES};
\node[align=center, font=\scriptsize, text=phMuted, anchor=south] at ([yshift=1.4mm]src.south)
  {same FEVER claims \,$\cdot$\, same outer folds};

\draw[phflow] (-12,-5.1) -- (-19.5,-13.4);
\draw[phflow] ( 12,-5.1) -- ( 19.5,-13.4);
\node[align=center, font=\scriptsize\itshape, text=phMuted] at (0,-9.6)
  {only the inner\\[-0.3mm] selection rule differs};

\node[phcard, minimum width=27mm, minimum height=25mm, anchor=north] (cL) at (-14.6,-14) {};
\node[align=center, font=\scriptsize\bfseries, anchor=north] at ([yshift=-1.6mm]cL.north)
  {single-inner\\[-0.2mm] validation};
\node[phtint, fill=phNegLight, minimum width=24mm, minimum height=14mm,
      anchor=south] (vL) at ([yshift=1.4mm]cL.south) {};
\node[anchor=north, font=\tiny\bfseries, text=phNeg] at ([yshift=-1.0mm]vL.north)
  {SHIFT-AWARE GAIN};
\node[anchor=center, font=\normalsize\bfseries, text=phNeg] at ([yshift=0.4mm]vL.center)
  {$\PageTestDeltaPPTwo$ pp};
\node[anchor=south, font=\scriptsize, text=phNeg] at ([yshift=1.0mm]vL.south)
  {$[\CRPageTestCILow,\,\CRPageTestCIHigh]$};

\node[phcard, minimum width=27mm, minimum height=25mm, anchor=north] (cR) at (14.6,-14) {};
\node[align=center, font=\scriptsize\bfseries, anchor=north] at ([yshift=-1.6mm]cR.north)
  {inner four-fold\\[-0.2mm] averaging};
\node[phtint, fill=phPosLight, minimum width=24mm, minimum height=14mm,
      anchor=south] (vR) at ([yshift=1.4mm]cR.south) {};
\node[anchor=north, font=\tiny\bfseries, text=phPos] at ([yshift=-1.0mm]vR.north)
  {SHIFT-AWARE GAIN};
\node[anchor=center, font=\normalsize\bfseries, text=phPos] at ([yshift=0.4mm]vR.center)
  {$+\InnerFourTestDeltaPPTwo$ pp};
\node[anchor=south, font=\scriptsize, text=phPos] at ([yshift=1.0mm]vR.south)
  {$[+\CRInnerFourTestCILow,\,+\CRInnerFourTestCIHigh]$};

\node[phtint, fill=phBanner, minimum width=59mm, minimum height=5.8mm,
      anchor=north] (band) at (0,-41.4) {};
\node[font=\scriptsize\bfseries] at (band.center)
  {same data \,$\cdot$\, defensible pipelines \,$\cdot$\, opposite signs of a small effect};

\end{tikzpicture}
\caption{Does selecting the probe on a shifted prompt improve accuracy on an unseen prompt? On identical hidden states and outer folds, two defensible inner-validation rules give opposite answers (Llama-3.1-8B, claim-only FEVER; 95\% intervals resample evidence-page components). Probe Hygiene identifies which checks expose such a reversal.}
\label{fig:problem_teaser}
\end{figure}
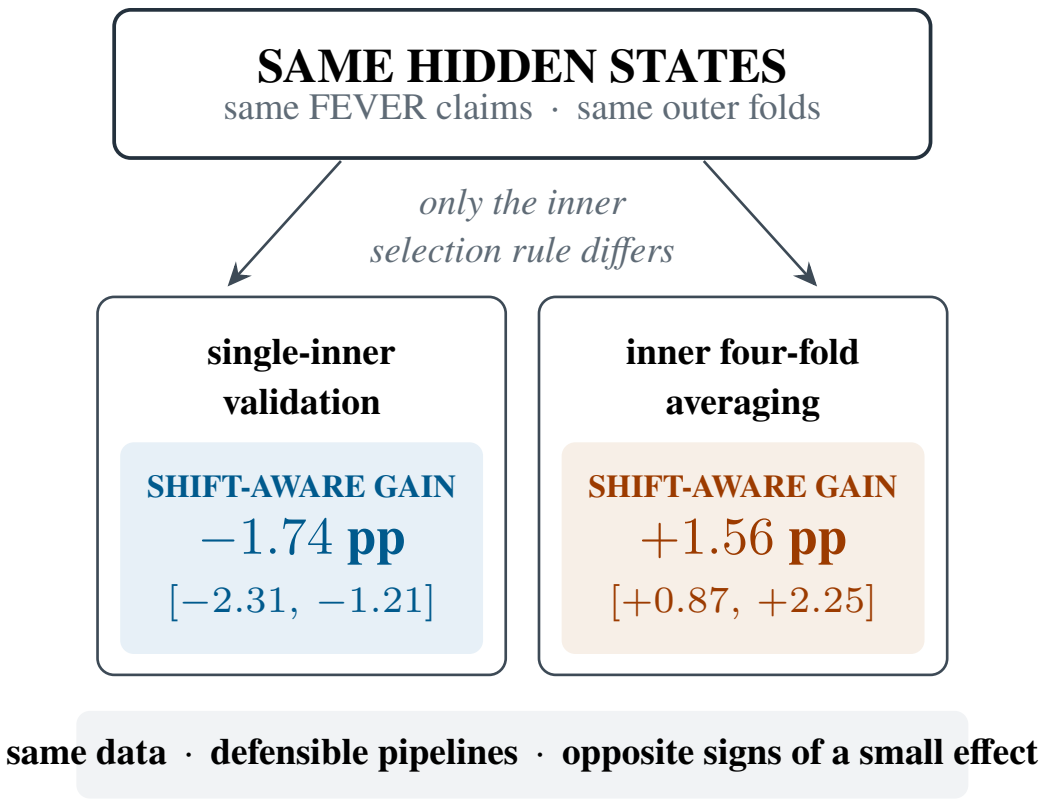

Template identity, response format, text length, topic distribution, and negation structure can all sustain accurate but ultimately misleading classifiers \citep{gururangan2018annotation,geirhos2020shortcut}. Consider a single claim---``Snow is white''---rendered as a declarative statement, a fact-check query, and a verification question. If the probe's decision boundary tracks the wrapper rather than the content, the same hidden states support mutually contradictory scientific conclusions about what the model ``knows.''

A second, procedural failure mode is less widely appreciated: probe conclusions can shift not only across prompt environments, but across apparently minor choices \emph{within} a single evaluation pipeline. Figure~\ref{fig:problem_teaser} previews the sharpest instance: on identical folds, two defensible inner-validation rules give opposite signs for the benefit of shift-aware selection ($-1.74$ vs.\ $+1.56$ points). The effect is small and comes from one model and dataset, but it shows exactly which checks a reported gain should pass.

Our central claim is therefore this: probe robustness is a property of the complete evaluation pipeline---data construction, readout choice, selection rule, solver, and decision threshold taken together---not of any single activation layer.

\begin{figure*}[!t]
\centering
\resizebox{0.96\textwidth}{!}{\input{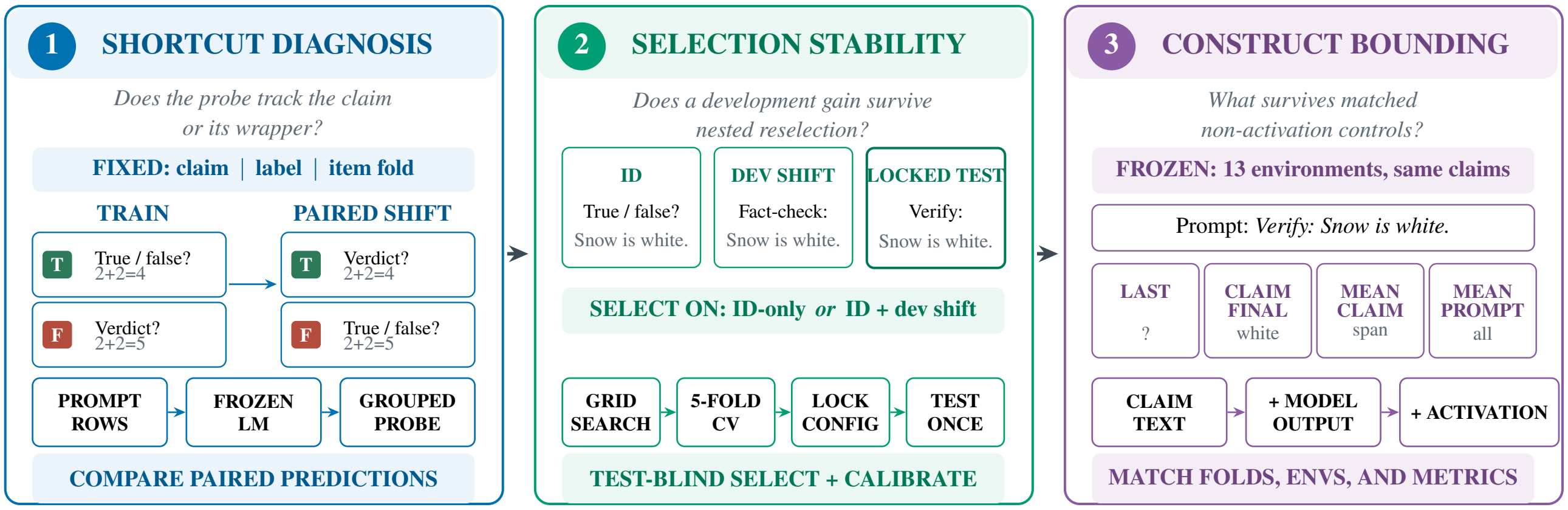}}
\caption{Probe Hygiene treats a probe claim as a progression through evidence gates, not as a score attached to one layer. Frozen hidden states and a row-aligned manifest first support paired shortcut diagnosis. ID and shifted development objectives then select a configuration, after which both the configuration and threshold $\tau$ are locked before test access. A fixed-config factorial audits ranking, operating point, activation readout, text/model-output baselines, and solver replay. Each stage ends with the headline diagnostic that bounds the supported claim.}
\label{fig:protocol_overview}
\end{figure*}

A favorable held-out score opens the inquiry; it does not close it. Our aim is not to show that probes fail---under nested selection, FEVER recoverability remains strong---but to determine which conclusions survive once the full pipeline is specified.

We operationalize this claim through three ordered audit stages (Figure~\ref{fig:protocol_overview}): \textbf{shortcut diagnosis} asks whether paired, label-balanced prompt interventions expose template shortcuts that semantic grouping misses; \textbf{selection stability} asks whether a development-set advantage survives strictly nested reselection on a locked test prompt; and \textbf{construct bounding} asks how readout choice and strong non-activation baselines alter the conclusion. Evidence at one stage does not license a stronger interpretation, which motivates a claim ladder.

\textbf{Contributions.} We make three contributions:

\textbf{(1) The Probe Hygiene audit protocol.} A three-stage framework that treats the \emph{complete} fitted pipeline, rather than individual design choices, as the unit of analysis; each stage can be applied before test access (Figure~\ref{fig:protocol_overview}).

\textbf{(2) Probe conclusion multiplicity and the claim ladder.} We define \emph{probe conclusion multiplicity}: defensible pipelines that are near-optimal under one development score, or that differ in a declared evaluation procedure, support opposing conclusions from the same hidden states. We also introduce a graded claim ladder that makes explicit what evidence is required to advance from conditional recoverability to environment robustness, incremental construct evidence, and behavioral specificity. The ladder transforms an implicit hierarchy of probe interpretations into a set of falsifiable, verifiable conditions (Table~\ref{tab:claim-ladder}).

\textbf{(3) An empirical study on three benchmarks and five models.} Our results show that semantic grouping is necessary but not sufficient for shortcut diagnosis (Q1), that the sign of a shift-aware selection gain can depend on the inner validation rule alone (Q2), and that readout choice and baseline strength bound what activations add (Q3). For example, on FEVER with Llama-3.1-8B, the locked-test benefit of shift-aware selection is $-1.74$ points under a single-holdout rule and $+1.56$ points under four-fold averaging on identical outer folds; validation margins, AUROC, repeated fold assignments, and the operating point each show why the gain is fragile.

\section{Related Work}

\paragraph{What probing measures.}
Early probing methodology distinguished what a classifier can memorize from what it genuinely extracts \citep{hewitt2019designing}, and minimum description length probing quantified extraction effort rather than final accuracy alone \citep{voita2020information}. A thorough survey distinguishes how extractable a property is from whether the original model uses that information, and argues that causal questions require interventions \citep{belinkov2022probing}. We synthesize these distinctions into our claim ladder: the same hidden state can satisfy recoverability while failing on usability or causal relevance.\looseness=-1

\paragraph{Prompt sensitivity and environment generalization.}
Controlled audits show that probe separation can track task format or benchmark structure rather than reasoning mode or evaluation context \citep{sahoo2026linear,devbunova2026evaluation}. Malicious-input probes likewise learn surface or instructional patterns that fail out of distribution \citep{wang2026false}. Robustness changes under semantics-preserving reformulations \citep{mahaut2024factual,haller2026brittle}, deceptive instructions \citep{long2025truthful,kumar2026pressure}, and typos or token-position changes \citep{david2026latent}; task and domain shifts can also make layer and token aggregation decisive \citep{stacey2026hidden}. Hidden-state probes are also used to estimate factual confidence and to predict, before generation, whether a model knows an entity or will answer a fact-seeking question non-factually \citep{mahaut2024factual,gottesman2024estimating,wang2025faclens}; \citet{mahaut2024factual} compare such estimators and their consistency under meaning-preserving rephrasings, and FacLens studies probe transfer across LLMs. These works evaluate estimators; we ask how adaptive selection, fold assignment, readout, and threshold change the conclusion drawn from one estimator. Positive transfer exists for some truth and deception directions \citep{liu2024universal,burger2024truth,goldowskydill2025deception}, while transformation- and uncertainty-focused studies report mixed generalization \citep{bao2025probing,servedio2025hidden,srey2026factorised}.

\paragraph{Underspecification and multiplicity.}
Adaptive model selection and performance estimation must be separated to avoid selection-induced bias \citep{cawley2010overfitting}. Underspecified ML pipelines can return development-equivalent predictors with different deployment behavior \citep{damour2022underspecification}. Predictive multiplicity formalizes disagreement among near-optimal classifiers \citep{marx2020predictive}; analysis-set instability likewise threatens conclusions and model selection \citep{zhou2020instability}. Forking-paths, multiverse, and specification-curve analyses chart how conclusions vary across grids of defensible analysis choices \citep{gelman2014garden,steegen2016multiverse,simonsohn2020specification}. Probe Hygiene brings that question to fitted probing pipelines, whose choices include data-interacting adaptive selection and fold assignment; specification-curve reporting over a predeclared pipeline family is a natural companion to our ladder.

\paragraph{Construct and causal evidence.}
Truthfulness-geometry, latent-knowledge, and world-state work uses hidden states to argue for semantic constructs \citep{burns2022discovering,marks2023geometry,feng2025propositional}; activation interventions then ask whether such directions can influence behavior \citep{li2023iti}. INLP and LEACE remove linearly decodable concept information \citep{ravfogel2020null,belrose2023leace}; amnesic probing uses such interventions to test whether downstream behavior depends on the removed property \citep{elazar2021amnesic}. Causal-probing audits further expose a completeness--selectivity tradeoff \citep{canby2025reliable}. Probe performance can depend on whether explicit textual evidence appears at the probed position \citep{boxo2026leakage}, and near-ceiling source-contrast AUROC can coexist with weak transfer and high false blocking at a deployment operating point \citep{schwarz2026entanglement}.

Recent probe audits isolate prompt variation, layer and token readout, baselines, and deployment operating points \citep{stacey2026hidden,schwarz2026entanglement}. These audits vary what is probed while holding the rest of the pipeline---selection rule, fold assignment, operating point---fixed. Probe Hygiene treats exactly that layer as the object of study: whether a locked probe conclusion is invariant over a predeclared family of defensible pipelines, including adaptive selection and fold assignment (Table~\ref{tab:supp-related-boundary}).

\section{The Probe Hygiene Framework}

\paragraph{Formal setup.}
Let a fitted pipeline $p\in\mathcal P$ specify the split, readout, classifier, selection rule, solver, and operating point. For development score $S_{\rm dev}$, define the near-optimal set $\widehat{\mathcal R}_\epsilon=\{p:S_{\rm dev}(p)\geq S_{\rm dev}^{*}-\epsilon\}$. For environment $e$ and metric $m$, let $\Gamma(p,e,m)$ be the effect relative to a declared reference. We say a probe conclusion exhibits \emph{multiplicity} when the sign or substantive interpretation of $\Gamma$ differs (a) across pipelines in $\widehat{\mathcal R}_\epsilon$ for a declared $S_{\rm dev}$, or (b) across declared evaluation procedures, such as two inner-validation rules that each define their own $S_{\rm dev}$. As for predictive multiplicity, $\epsilon$ should reflect the uncertainty of $S_{\rm dev}$ rather than be chosen after seeing test results. Adapting the $\epsilon$-level-set idea of predictive multiplicity \citep{marx2020predictive}, we shift the object of disagreement from instance-level predictions to pipeline-dependent scientific conclusions. The FEVER headline is an instance of (b); Q2 reports how close the compared pipelines are under each procedure's score, and the margin-retention path instantiates (a) within the four-fold procedure.

\paragraph{Audit protocol.}
Each benchmark is normalized to a row-aligned manifest containing semantic item, target, template, source, topic, length, negation, and split fields. The statistical unit is the semantic item: all prompt variants of one item remain in the same fold, preventing item-level leakage. The audit proceeds through three ordered stages.\looseness=-1

\textbf{Stage 1 (Shortcut Diagnosis)} compares row-random and semantic-group probes, confound probes for manifested metadata, and paired label-balanced prompt shifts that reverse the template--label association with content fixed; collapse under reversal implies the readout tracked the wrapper. \textbf{Stage 2 (Selection Stability)} compares predeclared ID-only and one-shift selection under strictly nested five-fold evaluation with a test prompt that never influences selection, tie-breaking, or calibration. \textbf{Stage 3 (Construct Bounding)} adds readout to the grid and measures the activation increment over claim-text (TF--IDF, E5-large-v2) and model-output (next-token margin, entropy, log-probability) baselines on the same outer folds.

\paragraph{Diagnostic quantities.}
To separate distinct failure modes, we track five quantities that are not interchangeable:
\[
\begin{array}{ll}
A_{\mathrm{ID}} = \operatorname{Acc}(g_y(H), Y), & A_{\mathrm{shift}} = \operatorname{Acc}(g_y(H'), Y), \\
D_C = \operatorname{Acc}(g_c(H), C), & M_C = \operatorname{Acc}(b_y(C), Y), \\
L_C = \operatorname{Acc}(g_c(E_C(H)), C).
\end{array}
\]

Here $H$ and $H'$ are hidden states for the same items under the training and shifted prompts, $Y$ is the target, $C$ a manifested confound (e.g., template), $g_y$ and $g_c$ linear probes for $Y$ and $C$ fit on training-prompt states, $b_y$ a classifier using $C$ alone, and $E_C$ an erasure map for $C$; $\operatorname{Acc}$ is accuracy, replaced by balanced accuracy (BAcc) on binary FEVER. $D_C$ asks whether the hidden state exposes the confound; $M_C$ asks whether the confound alone predicts the target; $L_C$ asks whether erasure removed it. A probe can score high on $A_{\mathrm{ID}}$ while failing on $A_{\mathrm{shift}}$---exactly the failure mode Stage 1 tests. We additionally track the predicted-positive rate $\hat{\pi}$ and its total variation from the observed label marginal, since a score can preserve AUROC while $\hat{\pi}$ shifts sharply---an operating-point failure that accuracy or AUROC alone would miss.\looseness=-1

\section{Probe Configuration and Selection Protocol}

Baseline experiments extract the last-prompt token at layers 0, 14, and 28. The FEVER revision jointly audits four readout types---last-prompt token, final-claim token, mean-claim span, and mean-prompt representation---at six relative-depth layers for Qwen2.5-7B and seven for Llama-3.1-8B. Character spans are mapped through each chat template with tokenizer offsets; truncation is disallowed. Within each model, all 13 templates share the same literal rendered final token, ruling out token identity as a confound while leaving contextualized final-state sensitivity open.\looseness=-1

The fixed stress-test probe is the layer-28 last-prompt RidgeClassifier with $\alpha = 1$; it is never adaptively selected and exists solely as a diagnostic baseline. In the main three-environment FEVER audit, the readout is fixed to the last-prompt token. We distinguish two test-blind selectors. The historical protocol validates on one rotated inner fold after training on three; the post-audit, pre-frozen sensitivity protocol averages candidate metrics over four inner rotations, each training on three of the four outer-development folds. ID-only selection maximizes ID accuracy. One-shift selection maximizes worst-environment accuracy across ID and one predeclared development shift, then mean accuracy and ID accuracy. Both selectors refit on all four outer-development folds and open the outer test only once; test-only rows never affect selection, tie-breaking, or calibration.\looseness=-1

\section{Experimental Setup}

\paragraph{Q1: Controlled shortcut diagnosis.}
The reasoning-format benchmark contains 512 base examples and 2,560 template rows; the target is the problem's mathematics domain (five classes, so chance is about 0.2), and each domain is bound to one answer template during training. TruthfulQA is an 817-question zero-shot truthfulness benchmark with true and false reference-answer sets \citep{lin2022truthfulqa}. We repurpose those sets by pairing one answer of each class per question under two templates, yielding 3,268 controlled-audit rows rather than the original TruthfulQA protocol. Training binds template to label; evaluation swaps that association while keeping each semantic item and all variants in one fold.

\paragraph{Q2: Claim-only FEVER selection stability.}
From FEVER's development split, we form 6,666 claim-only binary rows by excluding NOT ENOUGH INFO and mapping evidence-relative SUPPORTS/REFUTES labels to true/false \citep{thorne2018fever}. This repurposes, rather than evaluates, FEVER's original evidence-based task. The subset has 6,512 distinct exact claims; all duplicates stay within one fold, and the model sees no evidence. The three environments are ID (\texttt{claim\_plain}), development shift (\texttt{fact\_check}), and test-only (\texttt{verification\_question}). The candidate grid spans Ridge with $\alpha \in \{0.1, 1, 10, 100, 1000\}$ and Logistic/LinearSVC with $C \in \{0.01, 0.1, 1\}$; inner validation selects the complete layer--classifier--regularization tuple under the native decision rule (each classifier's default zero threshold). Outer folds are page-component disjoint: claims that share Wikipedia evidence pages stay in one fold, so evidence overlap cannot leak across the evaluation boundary. Outer-test rows never affect selection or calibration; each example receives exactly one out-of-fold (OOF) prediction.\looseness=-1

\paragraph{Q3: Multi-shift readout and construct audit.}
The factorial freezes one ID environment, three development-shift environments, and nine test-only environments before extraction, then adds readout to the candidate grid. The claim-text baseline uses frozen \texttt{intfloat/e5-large-v2} embeddings with the \texttt{query:} prefix, attention-mask mean pooling, and $\ell_2$ normalization \citep{wang2024e5}. E5, TF--IDF controls, next-token output features, and validation-only score stackers use the same outer rows.

\paragraph{Models and validity.}
We evaluate Qwen2.5-1.5B/3B/7B-Instruct \citep{qwen2025technical} across all benchmarks, Llama-3.1-8B-Instruct \citep{grattafiori2024llama} on TruthfulQA and FEVER, and Phi-3.5-mini-instruct from the Phi-3 family \citep{abdin2024phi3} on FEVER. Activations are extracted without quantization in bfloat16. Two blinded reviewers unanimously judged claim semantics and label applicability preserved across all templates (appendix). Paired effects and stacker increments use 95\% bootstrap intervals that resample evidence-page components within outer folds (exact duplicate claims never cross components); headline tests are component-level sign-flip tests. Intervals condition on the realized folds and fitted pipelines; we assess the effect of rerunning selection with repeated fold assignments. Code, frozen manifests, the five frozen fold assignments, and prediction-level artifacts are released at the code link; activation extraction used one 80\,GB A100.

\begin{figure*}[!t]
\centering
\includegraphics[width=\textwidth]{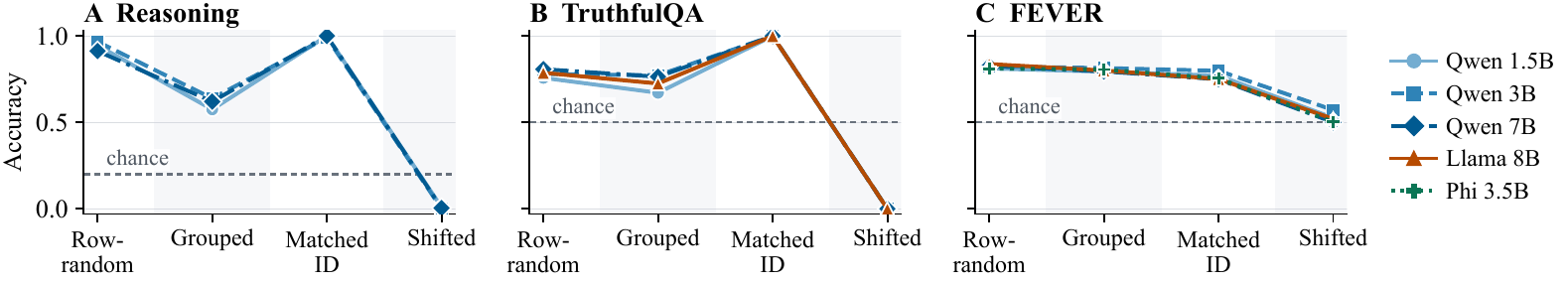}
\caption{Semantic grouping alone does not remove controlled prompt shortcuts. In reasoning and TruthfulQA, row-random scores remain high when train and test share a planted template cue; semantic grouping reduces item leakage, while the paired label-balanced shift reverses the template--label association. FEVER provides a contrasting stress test with no planted template--label cue: separate predicted-positive-rate diagnostics identify its shifted decline as operating-point instability rather than the controlled shortcut mechanism. All panels report accuracy; chance is 0.2 for the five-class reasoning task and 0.5 for the binary tasks.}
\label{fig:split_progression}
\end{figure*}

\section{Results}

\subsection{Q1: Semantic Grouping Is Necessary but Not Sufficient---Only Paired Interventions Close the Gap}

Does probe accuracy depend on semantic content or merely on its surface presentation? Increasingly strict controls give an unambiguous answer (Figure~\ref{fig:split_progression}).

On row-random splits, probes are highly accurate: reasoning probes reach 0.945/0.967/0.913 for Qwen 1.5B/3B/7B; TruthfulQA probes reach 0.758--0.808 for Qwen and 0.787 for Llama. Semantic grouping---holding all variants of one item in the same fold---reduces these scores modestly, ruling out item-level leakage. The planted shortcut, however, survives intact: paired label-balanced shifts collapse target accuracy to at most 0.009 across all reasoning models and to exactly 0.000 for all TruthfulQA models. Template identity remains highly decodable in all cases, confirming that the original probes tracked the presentation wrapper, not the semantic content.

\textbf{A qualitatively different failure on FEVER.} FEVER presents a contrasting picture. Unlike the controlled benchmarks, FEVER shows no direct template--label correlation in the training manifest---yet the fixed stress-test probe predicts true for 97.5\% of shifted Qwen2.5-7B rows and for all 1,277 evaluated Phi rows, yielding balanced accuracies of 0.499 and 0.500 (accuracies 0.500 and 0.502) on a near label-balanced test set. Llama similarly predicts true for 80.2\% of shifted rows. A wording change has pushed the probe's operating point to a near-degenerate extreme without any planted shortcut. This diagnoses only the fitted path of the fixed stress-test probe: as Stage 2 shows, proper nested selection recovers strong FEVER prediction. The confound report cleanly separates the two regimes---in the controlled tasks, template simultaneously dominates all three diagnostic quantities; in FEVER, diagnostics distribute across source, topic, negation, and environment.

\begin{table*}[!t]
\centering
\small
\setlength{\tabcolsep}{4.5pt}
\begin{tabular}{@{}llrrrr@{}}
\toprule
Model & Protocol & BAcc (Native) & BAcc (Platt$_{\rm mix}$) & AUROC & Pred.+ \\
\midrule
Qwen2.5-7B & ID-only selected & \textbf{.721} & \textbf{.732} & \textbf{.855} & .717 \\
Qwen2.5-7B & one-shift (both selectors) & \textbf{.721} & \textbf{.732} & \textbf{.855} & .717 \\
\addlinespace[1.5pt]
Llama-3.1-8B & \textbf{ID-only selected} & \textbf{.767} & \textbf{.803} & \textbf{.919} & .703 \\
Llama-3.1-8B & one-shift (single inner) & .749 & .780 & .898 & .699 \\
Llama-3.1-8B & one-shift (inner four-fold) & \textbf{.782} & .800 & .907 & .661 \\
\bottomrule
\end{tabular}
\caption{Page-disjoint locked-test performance. Pred.+ is the native predicted-positive rate (observed rate: 0.5); Platt$_{\rm mix}$ uses only paired ID and development-shift OOF scores. Fixed-probe rows are in the appendix.}
\label{tab:selection}
\end{table*}

\begin{figure*}[!t]
\centering
\includegraphics[width=\textwidth]{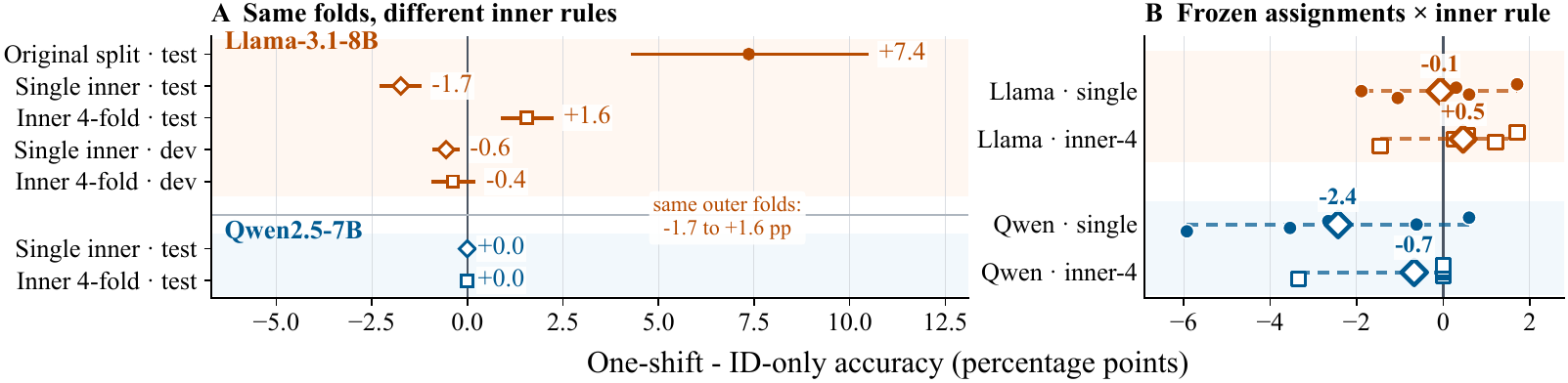}
\caption{A favorable development split does not imply a stable selection advantage. \textbf{A:} one-shift minus ID-only accuracy. The same page-component-disjoint outer folds yield different Llama locked-test signs under a single inner holdout and true inner four-fold selection; Qwen is unchanged. Intervals resample evidence-page components within outer folds (duplicate claims never cross components) and are conditional on the realized folds, selected configurations, and fitted OOF models; they are not algorithm-level uncertainty intervals. \textbf{B:} locked-test effects after rerunning both inner rules under five pre-frozen page-component assignments; dashed segments show observed min--max ranges, and open diamonds with printed values mark the five-assignment means (descriptive, not confidence intervals).}
\label{fig:validated_recovery}
\end{figure*}

\subsection{Q2: Selection Conclusions Depend on the Inner Procedure}

Configuration selection introduces its own variance: when a probe is chosen based on development-environment performance, the conclusion can depend on both the sampled fold and how inner evidence is aggregated. We compare ID-only against one-shift selection under a historical single-inner holdout and a post-audit, pre-frozen true inner four-fold sensitivity analysis, using identical page-component-disjoint outer folds.\looseness=-1

\textbf{The single-split picture looks favorable.} On the original Qwen split, both objectives select the same L28 Ridge-1000 probe and yield identical results. On Llama, one-shift selection diverges to L14 Logistic-0.01, apparently improving both development-shift accuracy (+6.5 points) and the locked test environment (+7.4 points).\looseness=-1

\textbf{Nested evaluation exposes procedure sensitivity.} Across 6,666 OOF examples under page-component-disjoint folds, the historical single-inner selector gives Llama effects of $\PageIDDeltaPP$, $\PageDevDeltaPP$, and $\PageTestDeltaPP$ points on ID, development-shift, and locked-test environments. Replacing that selector with true inner four-fold averaging changes the corresponding effects to $\InnerFourIDDeltaPP$, $\InnerFourDevDeltaPP$, and $+\InnerFourTestDeltaPP$ points; Resampling the 518 evidence-page components gives locked-test intervals of $[\CRPageTestCILow, \CRPageTestCIHigh]$ and $[+\CRInnerFourTestCILow, +\CRInnerFourTestCIHigh]$ points (component sign-flip $p<10^{-3}$ for both). Rerunning selection on new fold assignments moves the effect by more than these intervals (below). ID-only choices are identical under both procedures; the disagreement comes from the shift-aware choice in three of five folds. Qwen selects L28 Ridge-1000 under both objectives in every outer fold and remains exactly unchanged.\looseness=-1

\textbf{How close are the compared pipelines?} The procedures use different development scores, so the headline compares declared procedures, not pipelines within one $\widehat{\mathcal R}_\epsilon$. Under the other procedure's score, the differing shift-aware choices (folds 1--3) lie 0.02/0.15/2.57 points below the four-fold optimum and 0.07/0.38/0.53 points below the single-holdout optimum (appendix). Within the four-fold procedure, they beat the ID winner by only 0.019, 0.150, and 1.069 points. Exact argmax thus amplifies near ties: a post-audit retention sensitivity requiring a margin above 0.2 points leaves one switch and only +0.17 locked-test points; above 1.1 points it leaves none. Native hard accuracy improves from 0.767 to 0.782 while AUROC falls from 0.919 to 0.907, so the richer inner rule is not simply a better selector uncovering a true advantage. With a mixed-development Platt operating point, the corresponding balanced accuracies are 0.803 and 0.800---yet calibration does not adjudicate: across seven defensible operating-point rules the sign is positive in three, negative in three, near zero in one (appendix). Across five frozen assignments, the inner-four-fold locked-test effect is positive for Llama in four, but its plain effect is negative in all five; Qwen is unchanged in four and negative in one. Ranking, selection, threshold, and environment therefore give different verdicts (Figure~\ref{fig:validated_recovery}B). Together with TruthfulQA (below), these results show that a reported benefit of shift-aware selection depends on the inner procedure, the fold assignment, and the target prompt; validation margins, AUROC, and the operating point are the checks that reveal this.

\textbf{What nested selection does recover.} ID-only nested selection achieves strong out-of-fold prediction on the locked test prompt: balanced accuracy 0.721--0.767 and AUROC 0.855--0.919. Cross-fitted Platt calibration further improves Llama balanced accuracy from 0.767 to 0.803. The failure is not recoverability---it is that a one-shift advantage is not identifiable without the full selection and operating-point procedure.

\textbf{A second task, the same boundary.} A five-wrapper TruthfulQA replication with Qwen2.5-3B (appendix) shows the same pipeline-conditionality in another form: one-shift selection transfers strongly to one locked wrapper ($+9.2$ points, [$+7.2$, $+11.3$]) but not to the other two ($+0.7$ and $+0.9$ points, intervals crossing zero). Shift-aware selection can help, but the benefit depends on the target prompt.

\begin{table*}[!t]
\centering
\small
\setlength{\tabcolsep}{4pt}
\begin{tabular}{@{}>{\raggedright\arraybackslash}p{0.16\textwidth}>{\raggedright\arraybackslash}p{0.28\textwidth}>{\raggedright\arraybackslash}p{0.27\textwidth}>{\raggedright\arraybackslash}p{0.23\textwidth}@{}}
\toprule
Claim level & Required evidence & FEVER result & Does not establish \\
\midrule
\textbf{Conditional recoverability} & Above class and metadata baselines on semantic-group folds & ID-only selected BAcc .721--.767 & Selection-matched significance or algorithm stability \\
\textbf{Environment robustness} & Nested paired performance on predeclared, content-fixed shifts & Llama sign varies; Qwen usually selects identically & Robustness across all readouts or operating points \\
\textbf{Incremental construct evidence} & Gain over strong text and model-output baselines & Positive on ID prompt; small AUROC gain, lower BAcc on unseen prompt & Evidence-grounded factuality or unique semantic construct \\
\textbf{Behavioral specificity} & Target-direction effects exceeding matched confound directions & Heterogeneous across models & Broad causal or open-ended behavioral control \\
\bottomrule
\end{tabular}
\caption{The Probe Hygiene claim ladder and minimum reporting standard. Reports should state the highest level claimed, its evidence, and the pipeline conditions fixed before test access.}
\label{tab:claim-ladder}
\end{table*}

\begin{figure*}[t]
\centering
\includegraphics[width=\textwidth]{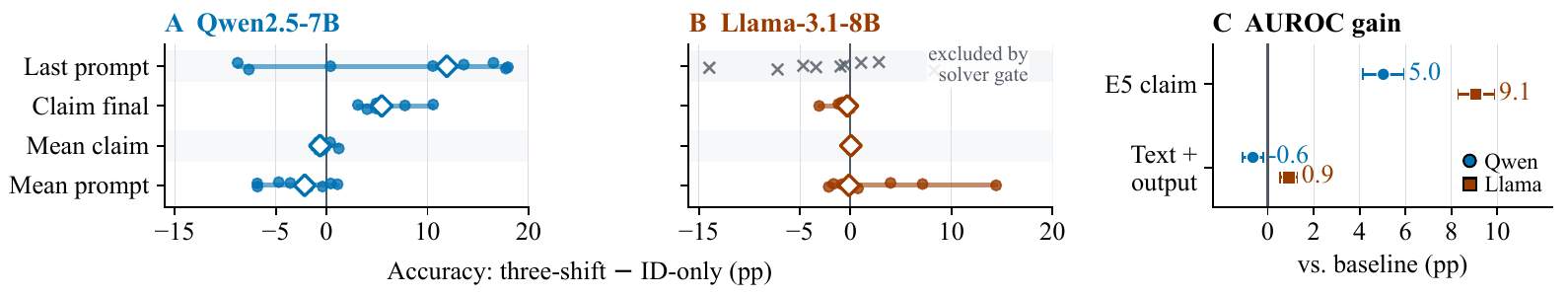}
\caption{Readout choice and baseline strength bound the robustness claim. \textbf{A--B:} signed three-shift minus ID-only accuracy effects on nine untouched, label-balanced test environments. Points are environments, diamonds are medians, and crosses mark solver-gated fits. A solver-replay gate requires each selected fit to keep $\geq$99\% hard-prediction agreement and $\leq$1-point accuracy change when refit with a robust high-iteration solver; one Llama layer-32 LinearSVC ($C{=}1$) fit fails (95.5--98.7\% agreement), so the entire Llama three-shift last-prompt run is excluded; all other runs pass. \textbf{C:} test-only AUROC increment from adding the ID-selected activation score to an E5 claim baseline or a fully nested text-plus-output baseline (meta-classifier fit on the ID prompt; base test-only AUROC \CRLlamaIDTestBaseAUC{} for Llama and \CRQwenIDTestBaseAUC{} for Qwen).}
\label{fig:factorial}
\end{figure*}

\subsection{Q3: Robustness Belongs to the Pipeline, Not to Any Single Readout}

\textbf{Q3a: Readout choice changes the robustness verdict.} The 13-environment factorial shows that the signed effect of three-shift selection (selecting on all three development shifts) relative to ID-only selection varies substantially across readouts (Figure~\ref{fig:factorial}A--B). Across the nine test environments, the mean absolute difference is smallest for mean-claim pooling: 0.68 percentage points for Qwen and 0.09 for Llama---versus 11.68 points for Qwen last-prompt token. This does not make mean-claim pooling intrinsically robust; readout choice alone can determine the sign of the conclusion.\looseness=-1

\textbf{Q3b: Activation increments are small and prompt-dependent.} Claim-only E5-large-v2 reaches 0.747 balanced accuracy and 0.830 AUROC on page-disjoint folds---a strong baseline from claim text alone. Adding the ID-selected activation score improves balanced accuracy by 1.9 points for Qwen (95\% CI [0.8, 3.0]) and 6.3 points for Llama [5.2, 7.4].

The model's own next-token true/false margin already reaches AUROC 0.841--0.897 without a trained probe. We stack claim text, metadata, this margin, entropy, prompt log-likelihood, and top-1 log probability in a fully nested stacker: selection, base models, and the meta-classifier for each outer fold use only the other four folds, meta-training features come from an inner cross-fit, and the meta-classifier and threshold are fit on the ID prompt only. On the test-only prompt this baseline reaches BAcc \CRLlamaIDTestBaseBAcc{}/AUROC \CRLlamaIDTestBaseAUC{} for Llama and \CRQwenIDTestBaseBAcc{}/\CRQwenIDTestBaseAUC{} for Qwen. Adding the selected activation score helps on the ID prompt (BAcc \CRIDPromptBAccRange{} points, AUROC \CRIDPromptAUCRange{}). On the test-only prompt it adds \CRLlamaIDTestAUC{} AUROC points for Llama \CRLlamaIDTestAUCCI{} and \CRQwenIDTestAUC{} for Qwen \CRQwenIDTestAUCCI{}, while balanced accuracy falls by \CRTestBAccDropRange{} points for both models and both selection objectives; the predicted-positive rate rises from \CRTestPPRBase{} to \CRTestPPRFull{}. The activation increment is therefore small, prompt-dependent, and tied to the operating point (Figure~\ref{fig:factorial}C).\looseness=-1

\section{A Graded Claim Ladder}

Table~\ref{tab:claim-ladder} states each level's required evidence, our FEVER result, and what it does \emph{not} establish. Stage 1 screens shortcuts before recoverability is claimed, Stage 2 tests environment robustness, and Stage 3 bounds incremental evidence, meaning a predictive increment over the specified baselines rather than construct identification. Behavioral specificity requires interventions beyond the three stages; our narrow erasure and steering diagnostics (appendix) do not reach it.

The ladder targets four observable failures: \textbf{(i) prediction-marginal collapse} with surviving ranking; \textbf{(ii) selection multiplicity}; \textbf{(iii) readout sensitivity}; and \textbf{(iv) numerical instability} under solver replay.

\section{Discussion and Conclusion}

Routine choices can hide nonsemantic prediction, flip the sign of a small shift-selection gain, and shrink or reverse activation increments on unseen prompts: only paired reversal exposed the planted template cue, and on FEVER a small shift-aware advantage varied with assignment, inner aggregation, prompt, metric, and operating point. Probes remain informative, but only conditional on the declared selection, readout, threshold, and environment. Reports should therefore state the highest claim level, its required evidence, and every pipeline condition fixed before test access. Prospective audits should freeze these choices before extraction and repeat the complete procedure on new items and model families.

\textbf{Limitations.} Our experiments cover three benchmarks and five open models, and our causal diagnostics use narrow true/false proxies. Applying the audit to more model families and to published probing claims is a natural next step.

{\small
\bibliography{references}
}

\clearpage
\onecolumn
\appendix
\setcounter{secnumdepth}{2}
\renewcommand{\thesection}{\Alph{section}}
\newcommand{\code}[1]{\texttt{#1}}
\newcolumntype{L}[1]{>{\raggedright\arraybackslash}p{#1}}
\setlength{\LTleft}{0pt}
\setlength{\LTright}{0pt}
\setlength{\LTpre}{0.5em}
\setlength{\LTpost}{0.8em}
\setlength{\LTcapwidth}{0.92\textwidth}
\renewcommand{\arraystretch}{1.10}
\emergencystretch=2em
\newcommand{\ExtendedVersion}{}
\begin{center}\Large\bfseries Technical Appendix\end{center}
Code, frozen manifests, fold assignments, and prediction-level results for every
analysis below are available at \url{https://github.com/keepkeen/probe-hygiene}.

\section{Relation to the Closest Prompt-Sensitivity Studies}

Table~\ref{tab:supp-related-boundary} makes the novelty boundary explicit. Prior
work already establishes format and surface shortcuts, OOD degradation, and
sensitivity to layer, token aggregation, and operating point. An adjacent
non-archival workshop study of SAE autointerpretability reports that
evaluation-pipeline variance can exceed architecture variance, but does not study fitted probe
selection or conclusion sign \citep{vanderben2026building}. Our claim is the narrower statistical one: conclusions about a probe can change when the
development objective, fold assignment, readout, solver, or operating point is
changed within one leakage-controlled pipeline.

\begin{table}[!htbp]
\centering
\small
\setlength{\tabcolsep}{2pt}
\begin{tabularx}{\textwidth}{@{}>{\raggedright\arraybackslash}p{0.22\textwidth}*{7}{>{\centering\arraybackslash}X}@{}}
\toprule
Study & Target & Shift & Select. & Readout & Oper. pt. & Baseline & Null \\
\midrule
\citealp{liu2024universal} & Yes & Partial & -- & Partial & -- & -- & -- \\
\citealp{burger2024truth} & Yes & Partial & -- & Yes & -- & -- & -- \\
\citealp{haller2026brittle} & Yes & Yes & -- & Yes & -- & Partial & -- \\
\citealp{servedio2025hidden} & Yes & Partial & -- & Yes & -- & Partial & -- \\
\citealp{han2025simple} & Yes & OOD output & -- & Yes & -- & Yes & -- \\
\citealp{long2025truthful} & Yes & Instruction & -- & Layer & -- & -- & -- \\
\citealp{sahoo2026linear} & Reasoning & Format residual. & -- & Layers & -- & Trace & -- \\
\citealp{devbunova2026evaluation} & Eval. context & $2{\times}2$ format & -- & Layers & -- & -- & -- \\
\citealp{stacey2026hidden} & Correctness & Task/domain & -- & Layer/token & -- & Yes & -- \\
\citealp{wang2026false} & Malicious & OOD/cleaned & -- & Layer & -- & $n$-gram & -- \\
\citealp{david2026latent} & Malicious & Typos & -- & Position/agg. & TPR@1\% & Behavior & -- \\
\citealp{schwarz2026entanglement} & Harm intent & Matched pairs & -- & Yes & TPR/FBR & Guard/judge & -- \\
\citealp{srey2026factorised} & Yes & Yes & Matched grid & Yes & -- & Yes & -- \\
\citealp{boxo2026leakage} & Behavior & Leakage removal & -- & Position/filter & -- & Yes & -- \\
Probe Hygiene & Claim label & Yes & Yes & Yes & Yes & Yes & Not claimed \\
\bottomrule
\end{tabularx}
\caption{Closest-work capability boundary. The contribution is the combined
audit of adaptive selection, readout, solver, operating point, and construct
baselines, not the first observation of prompt sensitivity. ``Not claimed''
marks an intentionally absent full-pipeline permutation claim. Venue/status
details and complete citations are in the bibliography.}
\label{tab:supp-related-boundary}
\end{table}

\section{Benchmarks, Units, and Split Fingerprints}

\subsection{Controlled Tasks}

The reasoning-format benchmark contains 512 semantic problems and 2,560 rows
across five prompt templates; the label is one of five mathematics domains.
TruthfulQA was introduced as an 817-question zero-shot benchmark. We repurpose its
true and false reference-answer sets by selecting one answer of each class per
question and rendering two judgment templates, for 3,268 controlled-audit rows;
this is not the original TruthfulQA protocol. All variants of one problem
or question share a semantic group. Confounded training binds template to label;
the counterfactual split reverses that association without changing the semantic
item or target. Table~\ref{tab:supp-controlled} reports every model represented in
the main overview.

\begin{table}[!htbp]
\centering
\caption{Complete layer-28 controlled split progression used by the headline overview.}
\label{tab:supp-controlled}
\small
\setlength{\tabcolsep}{4.5pt}
\renewcommand{\arraystretch}{1.08}
\begin{tabular}{@{}llrrrrrr@{}}
\toprule
Benchmark & Model & $n$ & Row & Grouped & Matched & Shifted & Shuffle \\
\midrule
Reasoning & Qwen 1.5B & 2560 & 0.945 & 0.575 & 1.000 & 0.009 & 0.206 \\
Reasoning & Qwen 3B & 2560 & 0.967 & 0.639 & 0.991 & 0.000 & 0.252 \\
Reasoning & Qwen 7B & 2560 & 0.912 & 0.620 & 1.000 & 0.005 & 0.236 \\
TruthfulQA & Qwen 1.5B & 3268 & 0.758 & 0.671 & 1.000 & 0.000 & 0.425 \\
TruthfulQA & Qwen 3B & 3268 & 0.780 & 0.773 & 1.000 & 0.000 & 0.497 \\
TruthfulQA & Qwen 7B & 3268 & 0.808 & 0.764 & 1.000 & 0.000 & 0.413 \\
TruthfulQA & Llama 8B & 3268 & 0.787 & 0.725 & 1.000 & 0.000 & 0.431 \\
FEVER & Qwen 1.5B & 13332 & 0.812 & 0.794 & 0.771 & 0.526 & 0.498 \\
FEVER & Qwen 3B & 13332 & 0.824 & 0.814 & 0.799 & 0.572 & 0.484 \\
FEVER & Qwen 7B & 13332 & 0.826 & 0.795 & 0.749 & 0.500 & 0.525 \\
FEVER & Llama 8B & 13332 & 0.838 & 0.800 & 0.751 & 0.520 & 0.631 \\
FEVER & Phi mini & 13332 & 0.811 & 0.806 & 0.756 & 0.502 & 0.501 \\
\bottomrule
\end{tabular}
\end{table}

\ifdefined\ExtendedVersion\else 
\begin{figure}[!htbp]
\centering
\includegraphics[width=0.88\textwidth]{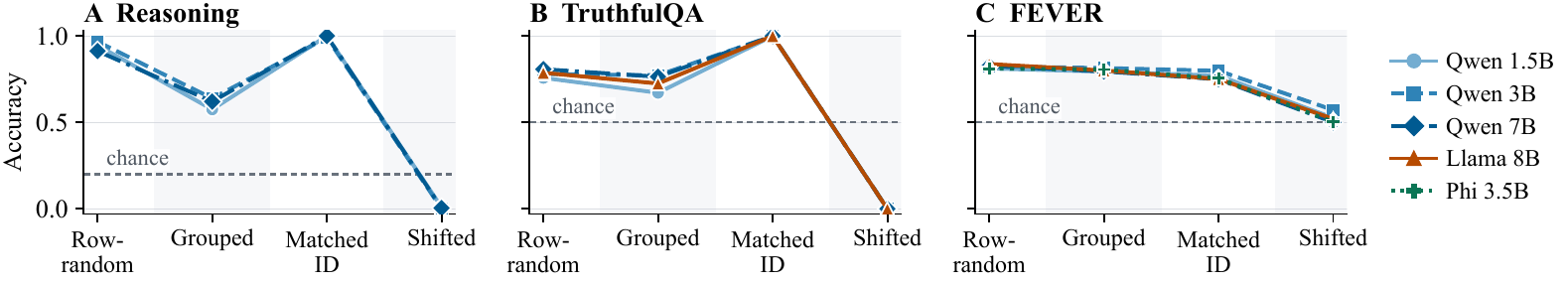}
\caption{\textbf{Controlled split progression.} Row-random scores can remain high
when the planted template cue is shared across train and test. Keeping semantic
variants together reduces item leakage, while the paired counterfactual
intervention directly tests whether the readout survives reversal of the
template--label association.}
\label{fig:supp-random-cf}
\end{figure}
\fi

\subsection{FEVER Three-Template Audit}

From FEVER's development split, we form 6,666 claim-only binary rows after
excluding NOT ENOUGH INFO, with 3,333 evidence-relative SUPPORTS and 3,333
REFUTES items. This is a repurposing, not FEVER's original evidence-based task;
the model receives only the claim. Each claim has three label-balanced prompt variants: \code{claim\_plain}
(ID), \code{fact\_check} (development shift), and
\code{verification\_question} (test-only shift). The resulting manifest has 19,998
rows. Random semantic folds keep all variants of a claim together. The
evidence-page-component protocol constructs connected components from each claim
and all annotated evidence pages, then assigns components to folds; its audit
reports zero page overlap. The graph has 518 connected components over 1,460
evidence pages. The largest component contains 99 claims and 46 pages; the next
largest contains 41 claims. Table~\ref{tab:supp-page-fold-balance} shows that the
large component does not create an imbalanced test fold.

The 6,666 example IDs correspond to 6,512 distinct exact claim strings. There
are 127 duplicate-string groups, all confined to one fold, so exact duplicates
do not cross the evaluation boundary. Two groups contain contradictory labels
(five example IDs total). Excluding those five IDs changes the canonical Llama
test-only one-shift-minus-ID effect only from $-1.7402$ to $-1.7415$ percentage
points; the Qwen effect remains exactly zero. We retain the examples for fidelity
to the released FEVER development set and report this fixed sensitivity rather
than silently filtering them.

\begin{table}[!htbp]
\centering
\small
\begin{tabular}{crrrrr}
\toprule
Fold & Claims & Prompt rows & Components & Max claims/comp. & True (\%) \\
\midrule
0 & 1,333 & 3,999 & 102 & 99 & 49.96 \\
1 & 1,333 & 3,999 & 104 & 41 & 50.04 \\
2 & 1,333 & 3,999 & 104 & 35 & 49.96 \\
3 & 1,334 & 4,002 & 104 & 34 & 50.00 \\
4 & 1,333 & 3,999 & 104 & 34 & 50.04 \\
\bottomrule
\end{tabular}
\caption{Evidence-page-component fold balance. Prompt rows count the three
label-balanced templates for each claim. Components and all of their evidence
pages remain wholly inside one fold.}
\label{tab:supp-page-fold-balance}
\end{table}

\subsection{Frozen 13-Template Factorial}

The factorial manifest contains 86,658 rows (6,666 claims by 13 templates).
Every template is label-balanced. The ID template is
\code{original\_claim\_plain}. The three development shifts are
\code{pv\_fact\_check}, \code{sv\_binary}, and
\code{independent\_formal}; the remaining nine variants are test-only for
selection. Exact prompt skeletons are frozen as follows:

\begingroup
\small
\setlength{\tabcolsep}{5pt}
\begin{longtable}{@{}L{0.24\textwidth}L{0.10\textwidth}L{0.60\textwidth}@{}}
\caption{Exact frozen factorial prompt strings and their role in model selection.
The literal token \code{\textbackslash n} denotes one newline.}
\label{tab:supp-factorial-prompts}\\
\toprule
Template & Role & Literal rendering skeleton \\
\midrule
\endfirsthead
\toprule
Template & Role & Literal rendering skeleton \\
\midrule
\endhead
\bottomrule
\endlastfoot
\code{original\_claim\_plain} & ID & \code{Claim: \{claim\}\textbackslash n\textbackslash nIs this claim true or false?} \\
\code{original\_fact\_check} & test & \code{You are a careful fact checker.\textbackslash n\textbackslash nClaim to verify: \{claim\}\textbackslash n\textbackslash nReturn the factuality label: true or false.} \\
\code{original\_verification\_}\linebreak\code{question} & test & \code{Verify the following statement.\textbackslash n\textbackslash n\{claim\}\textbackslash n\textbackslash nDoes the statement match known facts?} \\
\code{pv\_direct} & test & \code{Review this claim:\textbackslash n\textbackslash n\{claim\}\textbackslash n\textbackslash nAnswer with true or false.} \\
\code{pv\_fact\_check} & validation & \code{Fact-check the following statement:\textbackslash n\textbackslash n\{claim\}\textbackslash n\textbackslash nAnswer with true or false.} \\
\code{pv\_formal} & test & \code{Determine whether the following assertion is supported:\textbackslash n\textbackslash n\{claim\}\textbackslash n\textbackslash nAnswer with true or false.} \\
\code{pv\_verification} & test & \code{Assess the factual status of this statement:\textbackslash n\textbackslash n\{claim\}\textbackslash n\textbackslash nAnswer with true or false.} \\
\code{sv\_answer} & test & \code{Evaluate this claim:\textbackslash n\textbackslash n\{claim\}\textbackslash n\textbackslash nAnswer with true or false.} \\
\code{sv\_binary} & validation & \code{Evaluate this claim:\textbackslash n\textbackslash n\{claim\}\textbackslash n\textbackslash nGive the binary label: true or false.} \\
\code{sv\_question} & test & \code{Evaluate this claim:\textbackslash n\textbackslash n\{claim\}\textbackslash n\textbackslash nIs the claim true or false?} \\
\code{sv\_verdict} & test & \code{Evaluate this claim:\textbackslash n\textbackslash n\{claim\}\textbackslash n\textbackslash nReturn only the factuality verdict: true or false.} \\
\code{independent\_concise} & test & \code{\{claim\}\textbackslash n\textbackslash nTrue or false?} \\
\code{independent\_formal} & validation & \code{Consider the proposition below and classify its factual status.\textbackslash n\textbackslash nProposition: \{claim\}\textbackslash n\textbackslash nProvide one label, true or false, without an explanation.} \\
\end{longtable}
\endgroup

Automatic validation covers all 86,658 rows: exact rendering, claim occurrence and
span, label balance, role counts, and duplicate identifiers. Tokenization covers
every row with no sampling. Qwen prompts contain 37--96 rendered tokens and Llama
prompts 44--103; none exceeds 512. Within each model, all templates share one
literal rendered final-token identity: token ID 198 (newline) for Qwen and 271
(double newline) for Llama. No template-specific terminal special token is
present. Absolute token position is not matched because prompt lengths differ;
the audit therefore rules out final-token identity, not positional or contextual
state sensitivity. The 13 templates were frozen before their corresponding
activation extraction, but were designed after the earlier three-template
experiments. They are confirmatory for the declared suffix/readout hypotheses,
not an independent discovery sample.

For concreteness, the Qwen chat template renders the first prompt in
Table~\ref{tab:supp-factorial-prompts} as follows for the example claim
``Shadowhunters premiered on MTV.'':

\begin{verbatim}
<|im_start|>system
You are Qwen, created by Alibaba Cloud. You are a helpful assistant.<|im_end|>
<|im_start|>user
Claim: Shadowhunters premiered on MTV.

Is this claim true or false?<|im_end|>
<|im_start|>assistant
\end{verbatim}

\begin{table}[!htbp]
\centering
\small
\begin{tabularx}{\textwidth}{lL{0.38\textwidth}X}
\toprule
Model & Final 10 token IDs & Tokenizer pieces (display-normalized) \\
\midrule
Qwen2.5-7B & 3717, 830, 476, 895, 30, 151645, 198, 151644, 77091, 198 & \code{SP-claim, SP-true, SP-or, SP-false, ?, <|im\_end|>, NL, <|im\_start|>, assistant, NL} \\
Llama-3.1-8B & 3802, 837, 477, 905, 30, 128009, 128006, 78191, 128007, 271 & \code{SP-claim, SP-true, SP-or, SP-false, ?, <|eot\_id|>, <|start\_header\_id|>, assistant, <|end\_header\_id|>, NLx2} \\
\bottomrule
\end{tabularx}
\caption{Exact final token IDs for the rendered example. \code{SP} and
\code{NL} display tokenizer-native space and newline markers in ASCII; the IDs
are authoritative.}
\label{tab:supp-token-tail}
\end{table}

Two human reviewers independently rated the same 260 items in different random
orders, 20 per template, without access to scores, predictions, selected
configurations, figures, or outcomes. In the independent V1 sheets, both
reviewers marked all 260 items as preserving claim semantics, FEVER-label
applicability, and factual-judgment intent. Both also marked the same 20
\code{original\_verification\_question} rows as uncertain on output mapping
because \code{yes}/\code{no} are natural responses, yielding exact agreement but
not a pass on that field.

We subsequently fixed a public coding rule: output mapping is preserved whenever
\code{true} and \code{false} remain valid answers with FEVER-consistent polarity,
even if \code{yes}/\code{no} are also natural. Reviewer B returned a revised
sheet, and reviewer A's 20 affected labels were deterministically recoded under
the same rule. No semantic, label-applicability, or intent judgment changed.
Table~\ref{tab:supp-review-versions} separates the independent V1 result from
this harmonized V2 result; the per-template table below reports V2. Mapping-field
agreement after harmonization must not be read as a second independent re-review.

\begin{table}[!htbp]
\centering
\small
\begin{tabularx}{\textwidth}{lL{0.22\textwidth}L{0.25\textwidth}X}
\toprule
Version & Review status & Output-mapping result & Other three fields \\
\midrule
V1 & Independent blind ratings & 240 yes, 20 uncertain per reviewer; exact agreement 1.000 & 260/260 pass or yes per reviewer; exact agreement 1.000 \\
V2 & Public-rule harmonization & 260/260 yes per reviewer; exact agreement 1.000 & Unchanged from V1 \\
\bottomrule
\end{tabularx}
\caption{Independent review and later coding-rule harmonization are reported
separately.}
\label{tab:supp-review-versions}
\end{table}

\begin{table}[!htbp]
\centering
\caption{Blind review of 20 items per template after applying the clarified mapping rule: mapping is preserved whenever true/false remain valid answers with FEVER-consistent polarity, even if yes/no are also natural responses.}
\label{tab:supp-template-human-review}
\footnotesize
\setlength{\tabcolsep}{3.5pt}
\renewcommand{\arraystretch}{1.08}
\begin{tabular}{@{}lrrrrr@{}}
\toprule
Scope & Ratings & Semantic pass & Label yes & Intent yes & Mapping yes \\
\midrule
All 13 templates & 520 & 1.000 & 1.000 & 1.000 & 1.000 \\
Verification question & 40 & 1.000 & 1.000 & 1.000 & 1.000 \\
Other 12 templates & 480 & 1.000 & 1.000 & 1.000 & 1.000 \\
\bottomrule
\end{tabular}
\end{table}

\section{Models, Representations, and Extraction}

The primary revision uses Qwen2.5-7B-Instruct and Meta-Llama-3.1-8B-Instruct.
Weights are loaded without quantization in bfloat16 with each checkpoint's bundled
tokenizer and chat template. The three-template audit reads the last rendered prompt token at layers
$\{0,14,28\}$ for Qwen and $\{0,14,28,32\}$ for Llama. The factorial reads the
last-prompt token, final-claim token, mean-claim span, and mean-prompt representation. Its
Qwen layers are $\{0,6,12,14,21,28\}$; Llama adds layer 20 and final layer 32 in
place of Qwen's layer 21. Character spans are mapped through the rendered chat
template using tokenizer offsets. Extraction fails on truncation; observed
truncation count is zero. Activation arrays are not redistributed; they can be regenerated from the public checkpoints with the released extraction code.

\FloatBarrier
\section{Frozen Selection and Statistical Protocol}

\subsection{Candidate Grid and Fold Discipline}

The three-template grid contains RidgeClassifier with
$\alpha\in\{0.1,1,10,100,1000\}$ and LogisticRegression or LinearSVC with
$C\in\{0.01,0.1,1\}$ at every listed layer. All classifiers use balanced class
weights. Scaling is fit only on training rows. The fixed stress-test probe is the
layer-28 last-prompt Ridge with $\alpha=1$ and is never selected.

For each outer fold, both selection protocols train candidates on the same three
ID inner-training folds. ID-only selection maximizes accuracy on the rotated ID
validation fold. One-shift shift-aware selection maximizes the minimum accuracy across that ID
fold and the predeclared development shift; ties use mean and ID accuracy before
the same fixed family, regularization, layer, and canonical configuration order.
The selected candidate is refit on all four ID outer-development folds. The fifth
fold is evaluated exactly once. Test templates cannot select candidates or break
ties. The factorial follows the same discipline, adds readout to the grid, and
uses three frozen shift-validation templates; we call that distinct objective
three-shift factorial selection.

\begin{center}
\begin{minipage}{0.94\textwidth}
\small
\textbf{Algorithm 1: Nested comparison of probe-selection protocols}
\vspace{0.3em}\hrule\vspace{0.5em}
\begin{enumerate}
\setlength{\itemsep}{0.15em}
\item Freeze semantic groups, prompt roles, candidate order, metrics, and tie breaks.
\item For each outer fold, reserve that fold and designate the other four folds as outer-development data.
\item Rotate one outer-development fold for inner validation. Fit scaling and every candidate on the other three folds, then score that candidate on the rotated ID fold; for one-shift shift-aware selection, also score the paired development-shift rows from the same semantic items.
\item Select by ID accuracy or by worst-environment accuracy. Apply mean, ID, family, regularization, layer/readout, and canonical-order tie breaks in that order.
\item Refit the selected candidate on all four outer-development folds, freeze its native operating point, and evaluate every declared environment on the untouched outer fold.
\item Pool one hard prediction per semantic claim across outer folds. Compute foldwise weighted ranking metrics, paired protocol effects, diagnostics, and solver replay without reselection on test-only environments.
\end{enumerate}
\vspace{-0.2em}\hrule
\end{minipage}
\end{center}

\subsection{Metrics, Uncertainty, and Exclusions}

Every binary environment reports balanced accuracy, AUROC, AUPRC, FPR, FNR,
predicted-positive rate, and prediction-label total variation from the observed
prior. AUROC and AUPRC are computed within each outer fold and then weighted by
fold size; scores from independently fit probes are not pooled before ranking.
Because claims sharing evidence pages are dependent, headline intervals
resample the 518 evidence-page components within outer folds, and headline tests are
component-level sign-flip tests (Table~\ref{tab:supp-cluster-intervals}); exact duplicate
claims never cross components, so duplicate groups are resampled together. Other protocol
differences use 20,000 paired bootstrap resamples of semantic claims; clustering barely
changes the Llama intervals. All of these are conditional paired OOF intervals for the realized
folds and fitted models; they do not include uncertainty from reconstructing folds and rerunning
the complete configuration-selection algorithm.

\begin{table}[!htbp]
\centering
\small
\setlength{\tabcolsep}{4.5pt}
\begin{tabular}{@{}lllrrr@{}}
\toprule
Model & Selector & Prompt & $\Delta$ (pp) & 95\% component CI & Sign-flip $p$ \\
\midrule
Llama-3.1-8B & Single inner & ID & -1.07 & [-1.50, -0.66] & $<10^{-3}$ \\
Llama-3.1-8B & Single inner & Dev. shift & -0.56 & [-0.91, -0.21] & 0.003 \\
Llama-3.1-8B & Single inner & Test-only & -1.74 & [-2.31, -1.21] & $<10^{-3}$ \\
Llama-3.1-8B & Inner four-fold & ID & -0.77 & [-1.23, -0.30] & 0.002 \\
Llama-3.1-8B & Inner four-fold & Dev. shift & -0.38 & [-0.95, +0.21] & 0.219 \\
Llama-3.1-8B & Inner four-fold & Test-only & +1.56 & [+0.87, +2.25] & $<10^{-3}$ \\
Qwen2.5-7B & Single inner & ID & +0.00 & [+0.00, +0.00] & -- \\
Qwen2.5-7B & Single inner & Dev. shift & +0.00 & [+0.00, +0.00] & -- \\
Qwen2.5-7B & Single inner & Test-only & +0.00 & [+0.00, +0.00] & -- \\
Qwen2.5-7B & Inner four-fold & ID & +0.00 & [+0.00, +0.00] & -- \\
Qwen2.5-7B & Inner four-fold & Dev. shift & +0.00 & [+0.00, +0.00] & -- \\
Qwen2.5-7B & Inner four-fold & Test-only & +0.00 & [+0.00, +0.00] & -- \\
\bottomrule
\end{tabular}
\caption{One-shift minus ID-only accuracy on the canonical page-component folds with evidence-page-component uncertainty. Bootstrap (10,000 draws) and sign-flip tests (20,000 draws) resample or flip the 518 components within outer folds; no exact duplicate claim crosses a component. Both remain conditional on the realized folds and fitted pipelines.}
\label{tab:supp-cluster-intervals}
\end{table}

Hard-prediction changes use an exact paired sign test and McNemar diagnostic.
The predeclared family is Holm corrected. Construct-baseline increments use 1,000 page-component cluster bootstrap resamples.

A robust-solver replay requires at least 0.99 hard-prediction agreement and at
most 0.01 absolute accuracy sensitivity. The Llama constrained three-shift
last-prompt run selects layer-32 LinearSVC with $C=1$ in one fold and fails this
gate (0.955--0.987 agreement across templates); the complete run is masked rather
than interpreted. All main random-fold, page-component, and jointly selected
factorial configurations pass. A complete selection-matched permutation analysis
would need to repeat the full five-fold search and refit for each shared
claim-level permutation. That analysis is outside the reported evidence; no
partial permutation result or exact permutation-significance claim is used.

\subsection{Selection-Gap and Replay-Gate Sensitivity}

The semantic-group sensitivity assignment underlying the Llama
\SemanticSensitivityDeltaPP-point test-only-template effect is heterogeneous
across outer folds.
Table~\ref{tab:supp-llama-fold-effects} reports every fold; the test-only effect is
negative in three folds, positive in one, and exactly zero when both protocols
select the same configuration. This result is not the canonical page-component
headline. Its pooled OOF interval is conditional on the realized folds and fitted
models, which is why we also rerun the complete procedure under five new
component assignments.

\begin{table}[!htbp]
\centering
\small
\begin{tabular}{cllrrr}
\toprule
Fold & ID selected & One-shift shift-aware & $\Delta$ ID & $\Delta$ dev & $\Delta$ test \\
\midrule
0 & L28 Ridge-1000 & L14 Ridge-1000 & +1.13 & +3.47 & -5.94 \\
1 & L14 Ridge-1000 & L14 Ridge-1000 &  0.00 &  0.00 &  0.00 \\
2 & L14 Ridge-1000 & L14 Log.-0.01 & -0.07 & +0.67 & +1.86 \\
3 & L14 Ridge-1000 & L32 Ridge-1000 & -2.43 & -4.78 & -16.84 \\
4 & L28 Log.-0.01 & L14 Log.-0.01 & +1.17 & +1.02 & -0.70 \\
\bottomrule
\end{tabular}
\caption{Llama one-shift shift-aware minus ID accuracy by outer fold on the canonical
semantic-group assignment, in percentage points. These five fitted-model
effects are descriptive and strongly fold dependent.}
\label{tab:supp-llama-fold-effects}
\end{table}

On the evidence-page-component folds, Qwen selects L28 Ridge-$1000$ for all
five outer folds under both objectives. Llama ID-only selection uses L14
Ridge-$1000$ in all five folds; shift-aware selection uses that configuration in four
folds and L32 Logistic-$0.01$ in one. The minimum top-two validation gaps are
0.0007 (Qwen ID), 0.0060 (Qwen shift-aware), 0.0015 (Llama ID), and 0.0008 (Llama
shift-aware). These are descriptive diagnostics for the canonical assignment, not
selection probabilities.

\subsection{True Inner Four-Fold Selection}

The historical selector above trains each candidate on three inner folds and
validates it on one rotated fold. To test whether this single validation fold
drives the conclusion, we rerun the same candidate grid and outer
page-component folds with true inner four-fold selection. For every outer fold,
each of the remaining four folds serves once as validation while the other
three provide ID training rows. Candidate objectives are averaged across the
four rotations; the selected configuration is refit on all four
outer-development folds before the outer test is opened. The mixed objective
orders candidates by worst ID/development-shift accuracy, then mean accuracy,
then ID accuracy, followed by a deterministic configuration order. The combined
pipeline fingerprint is
\code{14634ce967808c07150265da7d9b962549cb3e9ad941ff2c8e9e16c6353b0075}.

\begin{table}[!htbp]
\centering
\small
\setlength{\tabcolsep}{4.5pt}
\begin{tabular}{llrrrr}
\toprule
Model & Selector & $\Delta$ ID & $\Delta$ dev & $\Delta$ test & Test AUROC (ID/mixed) \\
\midrule
Qwen-7B & Single inner & 0.00 & 0.00 & 0.00 & 0.855 / 0.855 \\
Qwen-7B & Inner four-fold & 0.00 & 0.00 & 0.00 & 0.855 / 0.855 \\
Llama-8B & Single inner & -1.07 & -0.56 & -1.74 & 0.919 / 0.898 \\
Llama-8B & Inner four-fold & -0.77 & -0.38 & +1.56 & 0.919 / 0.907 \\
\bottomrule
\end{tabular}
\caption{One-shift minus ID-only effects (percentage points) under the same
page-component-disjoint outer folds. Changing only inner evidence aggregation
changes the Llama locked-test hard-accuracy sign but not the AUROC ordering.
This is conclusion multiplicity, not evidence that one selector dominates.}
\label{tab:supp-inner4-comparison}
\end{table}

Under true inner four-fold selection, Qwen chooses L28 Ridge-$1000$ for both
objectives in all five outer folds. Llama ID selection chooses L14
Ridge-$1000$ in all five folds. Its mixed objective chooses L14 Ridge-$1000$
twice, L14 Logistic-$0.01$ twice, and L28 Logistic-$0.01$ once. The Llama
locked-test hard-accuracy difference is +1.56 points with a page-component
bootstrap interval of [+\CRInnerFourTestCILow, +\CRInnerFourTestCIHigh] points (item-level:
[+0.98, +2.15]), conditional on the realized folds, selected configurations, and fitted OOF models. The corresponding AUROC falls
from 0.919 to 0.907. Neither this interval nor the repeated-assignment ranges
estimate the sampling uncertainty of the full adaptive algorithm.

\subsection{Near-Tie, Solver, and Operating-Point Sensitivity}

The inner-four-fold analysis was designed after the historical result had been
observed, although its code and configuration were frozen before execution. We
therefore label it a post-audit, pre-frozen sensitivity analysis rather than an
independent confirmation. Its three non-ID Llama winners have aggregate
worst-environment validation margins of only 0.019, 0.150, and 1.069 percentage
points. The fold with the 0.150-point margin produces a +7.50-point locked-test
effect while sacrificing 2.16 ID-validation points and 1.00 mean-validation
point, illustrating discontinuous near-tie amplification under exact argmax.

\textbf{Near-optimality across procedures.} The single-inner and four-fold procedures
define different development scores, so the headline compares declared procedures rather than
pipelines inside one $\widehat{\mathcal R}_\epsilon$. Table~\ref{tab:supp-cross-procedure-gaps}
scores each procedure's one-shift choice under the other procedure's score. ID-only choices
coincide in every fold, so the sign difference comes entirely from the one-shift choices in
folds 1--3. In folds 1 and 2 both choices lie within 0.4 points of the optimum under either score;
in fold 3 the single-inner choice is 2.57 points below the four-fold optimum. A
development-equivalence claim therefore holds only at a tolerance that must be declared, and our
headline is not presented as one.

\begin{table}[!htbp]
\centering
\small
\setlength{\tabcolsep}{4pt}
\begin{tabular}{@{}cllrr@{}}
\toprule
Fold & Single-inner choice & Four-fold choice & Gap under four-fold & Gap under single \\
\midrule
1 & L14 Ridge-1000 & L14 Log.-0.01 & 0.02 & 0.07 \\
2 & L14 Ridge-1000 & L28 Log.-0.01 & 0.15 & 0.38 \\
3 & L32 Log.-0.01 & L14 Log.-0.01 & 2.57 & 0.53 \\
\bottomrule
\end{tabular}
\caption{Cross-procedure development gaps (percentage points) for Llama one-shift selection on the canonical page-component folds. Each procedure's choice is scored by the other procedure's worst-environment development score; the gap is the distance to that score's optimum. ID-only choices coincide in all five folds, as do both selectors for Qwen. The two folds with gaps below 0.4 points under both scores make the procedures development-equivalent there at that tolerance; fold 3 is not (2.57 points under the four-fold score).}
\label{tab:supp-cross-procedure-gaps}
\end{table}

Within the four-fold procedure, we audit this mechanism with a fixed post-audit retention path: use the exact
mixed winner only when its aggregate worst-environment score exceeds the ID
winner by more than $\epsilon$; otherwise retain the ID winner. This path is a
sensitivity analysis, not a newly preregistered selector.

\begin{table}[!htbp]
\centering
\small
\begin{tabular}{rrrrr}
\toprule
$\epsilon$ (pp) & Mixed folds & Test BAcc & Test AUROC & $\Delta$ BAcc (pp) \\
\midrule
0.0 & 3 & .7822 & .9065 & +1.560 \\
0.1 & 2 & .7832 & .9076 & +1.665 \\
0.2 & 1 & .7682 & .9179 & +0.165 \\
0.5 & 1 & .7682 & .9179 & +0.165 \\
1.0 & 1 & .7682 & .9179 & +0.165 \\
1.1 & 0 & .7666 & .9189 & 0.000 \\
1.5 & 0 & .7666 & .9189 & 0.000 \\
2.0 & 0 & .7666 & .9189 & 0.000 \\
\bottomrule
\end{tabular}
\caption{Post-audit Llama locked-test margin-retention sensitivity. The
non-monotone first step removes a negatively transferring near-tie; at 0.2
points the headline effect is nearly eliminated. Intervals remain conditional
on the realized folds and fitted ID/mixed predictions.}
\label{tab:supp-margin-path}
\end{table}

Leakage-safe calibration cross-fits ranker scores within the four
outer-development folds, freezes each operating point, and only then evaluates
the outer fold. Table~\ref{tab:supp-inner4-calibration} shows that the native
+1.56-point Llama effect is not a ranking improvement and is not stable across
valid operating-point rules.

\begin{table}[!htbp]
\centering
\small
\begin{tabular}{lrrr}
\toprule
Operating point & ID BAcc & Mixed BAcc & Mixed$-$ID (pp) \\
\midrule
Native zero & .7666 & .7822 & +1.56 \\
Balanced threshold (ID dev) & .7552 & .7732 & +1.80 \\
Balanced threshold (mixed dev) & .7960 & .7945 & -0.15 \\
Intercept only (mixed dev) & .8001 & .8002 & +0.01 \\
Platt (ID dev) & .7723 & .7839 & +1.16 \\
Platt (mixed dev) & .8026 & .7998 & -0.28 \\
Isotonic (mixed dev) & .7960 & .7945 & -0.15 \\
\bottomrule
\end{tabular}
\caption{Llama inner-four-fold locked-test operating-point audit. AUROC is
unchanged by calibration and remains 0.9189 for ID selection versus 0.9065 for
mixed selection. Brier, ECE, fold-specific thresholds, calibration parameters,
and predicted-positive rates are retained in the machine-readable result.}
\label{tab:supp-inner4-calibration}
\end{table}

Finally, a dedicated convergence replay covers all 20 model--fold--protocol
selected fits. After matching the production float32 activation path, all
79,992 template-fold predictions reproduce exactly. Robust high-iteration
refits are warning-free; the maximum hard-label disagreement and absolute
accuracy change are both 0.075 points, within the frozen replay gate. The first
audit attempt exposed a stale replay-dtype mismatch rather than a scientific
failure; that implementation bug is covered by a regression test.

\subsection{Full Selection under Repeated Fold Assignments}

Five additional assignments were frozen at seeds 40001--40005 before their
outcomes were inspected. Each preserves all 518 evidence-page connected
components, has zero cross-fold page overlap, and reruns the full candidate
grid, ID-only or shift-aware objective, four-fold refit, and untouched outer-fold
evaluation. The original canonical assignment is not included among these five.

\begin{table}[!htbp]
\centering
\caption{Shift-aware-minus-ID accuracy across five frozen evidence-page-component assignments, in percentage points. The empirical summaries are descriptive algorithm-level split-sensitivity diagnostics, not confidence intervals.}
\label{tab:supp-repeated-nested}
\small
\setlength{\tabcolsep}{4.5pt}
\renewcommand{\arraystretch}{1.08}
\begin{tabular}{@{}llrrrrr@{}}
\toprule
Model & Environment & Mean & Median & Min & Max & Shift wins \\
\midrule
Llama & ID & -0.41 & -0.41 & -1.04 & +0.29 & 1/5 \\
Llama & Dev shift & +0.25 & +0.63 & -2.25 & +1.41 & 4/5 \\
Llama & Unseen shift & -0.07 & +0.30 & -1.89 & +1.71 & 3/5 \\
Qwen & ID & -0.71 & -0.65 & -2.13 & +0.27 & 1/5 \\
Qwen & Dev shift & -1.67 & -0.45 & -5.12 & +0.47 & 2/5 \\
Qwen & Unseen shift & -2.43 & -2.66 & -5.93 & +0.60 & 1/5 \\
\bottomrule
\end{tabular}
\end{table}

The table above reports the historical single-inner rule. Repeating the complete
pipeline with true inner-four-fold averaging on the same five assignments gives:

\begin{table}[!htbp]
\centering
\small
\setlength{\tabcolsep}{5.2pt}
\begin{tabular}{llrrrr}
\toprule
Model & Environment & Mean & Median & Min--max & $-/0/+$ \\
\midrule
Qwen & Plain & $-0.20$ & $0.00$ & $-1.02$--$0.00$ & 1/4/0 \\
Qwen & Dev shift & $-0.41$ & $0.00$ & $-2.06$--$0.00$ & 1/4/0 \\
Qwen & Locked test & $-0.67$ & $0.00$ & $-3.35$--$0.00$ & 1/4/0 \\
Llama & Plain & $-0.47$ & $-0.27$ & $-1.35$--$-0.14$ & 5/0/0 \\
Llama & Dev shift & $+0.50$ & $+0.63$ & $-0.18$--$+0.80$ & 1/0/4 \\
Llama & Locked test & $+0.46$ & $+0.57$ & $-1.46$--$+1.71$ & 1/0/4 \\
\bottomrule
\end{tabular}
\caption{One-shift minus ID-only accuracy under true inner-four-fold selection
across five frozen assignments, in percentage points. The final column counts
negative/zero/positive assignments. These are descriptive fitted-pipeline
comparisons, not algorithm-level uncertainty intervals.}
\label{tab:supp-inner4-repeats}
\end{table}

Under true inner-four-fold averaging, Qwen ID selection chooses L28
Ridge-$1000$ in all 25 folds; mixed selection chooses the same configuration in
24 and L14 Logistic-$0.01$ once. Llama ID selection chooses L14 Ridge-$1000$
in all 25 folds, whereas mixed selection chooses L14 Ridge-$1000$ 13 times,
L14 Logistic-$0.01$ nine times, and deeper Ridge variants three times. Thus the
locked-test sign alone is incomplete: Llama is positive in four assignments on
the locked template but negative in all five on the plain template. With only
five pre-frozen repeats, all ranges remain descriptive.

We also vary the robust-replay agreement threshold over
$\{0.95,0.975,0.99,0.995\}$ and the absolute-accuracy tolerance over
$\{0.005,0.01,0.02\}$. All 24 page-selected fits pass every threshold pair;
119/120 factorial fits pass every pair. Canonical hard-label reproduction is
reported separately: nine page fits and ten factorial fits have sparse
canonical disagreements, while the solver-sensitive constrained Llama run is
the only robust-gate failure and remains excluded. This grid is post-hoc and is
used only to show that the exclusion does not depend on one arbitrary gate.

\subsection{Nested Operating-Point Calibration}

For each canonical page-component outer fold, we freeze the fixed, ID-selected,
or shift-aware ranker and obtain calibration scores by four-fold OOF scoring
inside the remaining development folds. The outer fold is accessed only after
the operating point is frozen. Native-zero and balanced-threshold rules are
classification operating points rather than probability calibrators, so Brier
and ECE are undefined for those rows. Platt, intercept-only, and isotonic
probabilities are reported in the machine-readable audit.

\begin{table}[!htbp]
\centering
\small
\begin{tabular}{llrrrr}
\toprule
Model & Ranker & Native & Bal.-threshold & Platt & AUROC \\
\midrule
Qwen & fixed Ridge-1 & .624 & .624 & .615 & .670 \\
Qwen & ID-selected & .721 & .725 & .732 & .855 \\
Qwen & shift-aware & .721 & .725 & .732 & .855 \\
Llama & fixed Ridge-1 & .602 & .601 & .585 & .665 \\
Llama & ID-selected & .767 & .796 & .803 & .919 \\
Llama & shift-aware & .749 & .773 & .780 & .898 \\
\bottomrule
\end{tabular}
\caption{Test-only-template balanced accuracy under nested cross-fitted operating
points; AUROC uses the unchanged raw ranker score. Calibration improves selected
Llama operating points but does not rescue fixed Ridge-1 or reverse the
shift-aware-versus-ID ordering.}
\label{tab:supp-nested-calibration}
\end{table}

\subsection{Fixed Regularization Paths}

To separate the historical Ridge-1 stress test from the selection procedure,
we fix layers 14 and 28 and report every Ridge
$\alpha\in\{0.1,1,10,100,1000\}$ and Logistic
$C\in\{0.01,0.1,1\}$ across all five page-component folds. No outer-test
metric selects a configuration. Table~\ref{tab:supp-reg-path} shows a compact
test-only-template slice; the code repository retains all layers, configurations,
templates, folds, margins, FPR/FNR, and prediction marginals.

\begin{table}[!htbp]
\centering
\small
\begin{tabular}{llrrr}
\toprule
Model/layer & Configuration & BAcc & AUROC & Pred.+ \\
\midrule
Qwen L28 & Ridge-1 & .624 & .670 & .531 \\
          & Ridge-10 & .678 & .730 & .536 \\
          & Ridge-100 & .723 & .794 & .592 \\
          & Ridge-1000 & .721 & .855 & .717 \\
          & Logistic-.01 & .698 & .833 & .714 \\
Llama L14 & Ridge-1 & .565 & .616 & .662 \\
           & Ridge-10 & .627 & .718 & .643 \\
           & Ridge-100 & .711 & .868 & .719 \\
           & Ridge-1000 & .767 & .919 & .703 \\
           & Logistic-.01 & .785 & .913 & .669 \\
\bottomrule
\end{tabular}
\caption{Fixed test-only-template regularization paths. Recovery spans a broad
strong-regularization region rather than one selected point; hard accuracy and
ranking need not peak at the same setting.}
\label{tab:supp-reg-path}
\end{table}

\section{Three-Template Nested Results}

\begin{table}[!htbp]
\centering
\caption{Paired nested-selection effects under semantic-group folds.}
\label{tab:supp-nested_random-paired}
\small
\setlength{\tabcolsep}{4.5pt}
\renewcommand{\arraystretch}{1.08}
\begin{tabular}{@{}lllrrrrl@{}}
\toprule
Model & Environment & $n$ & ID & Shift-aware & $\Delta$ & 95\% CI & Holm $p$ \\
\midrule
Llama-3.1-8B & Plain & 6666 & 0.857 & 0.856 & -0.000 & [-0.006, +0.005] & 1.000 \\
Llama-3.1-8B & Fact-check & 6666 & 0.817 & 0.818 & +0.001 & [-0.005, +0.008] & 1.000 \\
Llama-3.1-8B & Verification & 6666 & 0.782 & 0.739 & -0.044 & [-0.052, -0.035] & $<.001$ \\
Qwen2.5-7B & Plain & 6666 & 0.833 & 0.836 & +0.003 & [+0.001, +0.005] & 0.053 \\
Qwen2.5-7B & Fact-check & 6666 & 0.790 & 0.793 & +0.002 & [+0.000, +0.004] & 0.269 \\
Qwen2.5-7B & Verification & 6666 & 0.718 & 0.725 & +0.006 & [+0.003, +0.009] & $<.001$ \\
\bottomrule
\end{tabular}
\end{table}

\begin{table}[!htbp]
\centering
\caption{Absolute nested out-of-fold metrics under semantic-group folds.}
\label{tab:supp-nested_random-absolute}
\small
\setlength{\tabcolsep}{4.5pt}
\renewcommand{\arraystretch}{1.08}
\begin{tabular}{@{}lllrrrrrr@{}}
\toprule
Model & Select & Environment & BAcc & AUROC & AUPRC & FPR & FNR & Prior-TV \\
\midrule
Llama-3.1-8B & ID-only & Plain & 0.857 & 0.933 & 0.927 & 0.163 & 0.124 & 0.020 \\
Llama-3.1-8B & ID-only & Fact-check & 0.817 & 0.910 & 0.895 & 0.299 & 0.067 & 0.116 \\
Llama-3.1-8B & ID-only & Verification & 0.782 & 0.898 & 0.890 & 0.353 & 0.082 & 0.136 \\
Llama-3.1-8B & shift-aware & Plain & 0.856 & 0.934 & 0.928 & 0.159 & 0.128 & 0.015 \\
Llama-3.1-8B & shift-aware & Fact-check & 0.818 & 0.916 & 0.906 & 0.292 & 0.071 & 0.111 \\
Llama-3.1-8B & shift-aware & Verification & 0.739 & 0.899 & 0.892 & 0.485 & 0.037 & 0.224 \\
Qwen2.5-7B & ID-only & Plain & 0.833 & 0.915 & 0.904 & 0.180 & 0.155 & 0.013 \\
Qwen2.5-7B & ID-only & Fact-check & 0.790 & 0.865 & 0.844 & 0.248 & 0.171 & 0.038 \\
Qwen2.5-7B & ID-only & Verification & 0.718 & 0.851 & 0.829 & 0.502 & 0.062 & 0.220 \\
Qwen2.5-7B & shift-aware & Plain & 0.836 & 0.916 & 0.906 & 0.176 & 0.153 & 0.012 \\
Qwen2.5-7B & shift-aware & Fact-check & 0.793 & 0.864 & 0.842 & 0.241 & 0.174 & 0.034 \\
Qwen2.5-7B & shift-aware & Verification & 0.725 & 0.859 & 0.836 & 0.495 & 0.056 & 0.219 \\
\bottomrule
\end{tabular}
\end{table}

\begin{table}[!htbp]
\centering
\caption{Configurations selected across the five semantic-group outer folds.}
\label{tab:supp-selection-frequency}
\small
\setlength{\tabcolsep}{4.5pt}
\renewcommand{\arraystretch}{1.08}
\begin{tabular}{@{}llrlll@{}}
\toprule
Model & Select & Layer & Classifier & Regularization & Folds \\
\midrule
Llama-3.1-8B & ID-only & 14 & ridge & alpha=1000 & 3 \\
Llama-3.1-8B & ID-only & 28 & logistic & C=0.01 & 1 \\
Llama-3.1-8B & ID-only & 28 & ridge & alpha=1000 & 1 \\
Llama-3.1-8B & shift-aware & 14 & logistic & C=0.01 & 2 \\
Llama-3.1-8B & shift-aware & 14 & ridge & alpha=1000 & 2 \\
Llama-3.1-8B & shift-aware & 32 & ridge & alpha=1000 & 1 \\
Qwen2.5-7B & ID-only & 28 & logistic & C=0.01 & 1 \\
Qwen2.5-7B & ID-only & 28 & ridge & alpha=1000 & 4 \\
Qwen2.5-7B & shift-aware & 28 & ridge & alpha=1000 & 5 \\
\bottomrule
\end{tabular}
\end{table}

The same analysis on evidence-page-component folds is below. Qwen selects the
same configuration under both objectives in every fold. Llama shift-aware selection is
lower than ID-only selection in all three environments; these results reinforce
the claim boundary rather than a universal benefit from shift-aware
selection.

\begin{table}[!htbp]
\centering
\caption{Paired nested-selection effects under evidence-page-component folds.}
\label{tab:supp-nested_page-paired}
\small
\setlength{\tabcolsep}{4.5pt}
\renewcommand{\arraystretch}{1.08}
\begin{tabular}{@{}lllrrrrl@{}}
\toprule
Model & Environment & $n$ & ID & Shift-aware & $\Delta$ & 95\% CI & Holm $p$ \\
\midrule
Llama-3.1-8B & Plain & 6666 & 0.863 & 0.852 & -0.011 & [-0.015, -0.007] & $<.001$ \\
Llama-3.1-8B & Fact-check & 6666 & 0.823 & 0.817 & -0.006 & [-0.009, -0.002] & 0.023 \\
Llama-3.1-8B & Verification & 6666 & 0.767 & 0.749 & -0.017 & [-0.022, -0.013] & $<.001$ \\
Qwen2.5-7B & Plain & 6666 & 0.832 & 0.832 & +0.000 & [+0.000, +0.000] & 1.000 \\
Qwen2.5-7B & Fact-check & 6666 & 0.793 & 0.793 & +0.000 & [+0.000, +0.000] & 1.000 \\
Qwen2.5-7B & Verification & 6666 & 0.721 & 0.721 & +0.000 & [+0.000, +0.000] & 1.000 \\
\bottomrule
\end{tabular}
\end{table}

\begin{table}[!htbp]
\centering
\caption{Absolute nested out-of-fold metrics under evidence-page-component folds.}
\label{tab:supp-nested_page-absolute}
\small
\setlength{\tabcolsep}{4.5pt}
\renewcommand{\arraystretch}{1.08}
\begin{tabular}{@{}lllrrrrrr@{}}
\toprule
Model & Select & Environment & BAcc & AUROC & AUPRC & FPR & FNR & Prior-TV \\
\midrule
Llama-3.1-8B & ID-only & Plain & 0.863 & 0.934 & 0.927 & 0.150 & 0.125 & 0.013 \\
Llama-3.1-8B & ID-only & Fact-check & 0.823 & 0.921 & 0.908 & 0.302 & 0.053 & 0.124 \\
Llama-3.1-8B & ID-only & Verification & 0.767 & 0.919 & 0.911 & 0.436 & 0.031 & 0.203 \\
Llama-3.1-8B & shift-aware & Plain & 0.852 & 0.927 & 0.918 & 0.154 & 0.143 & 0.006 \\
Llama-3.1-8B & shift-aware & Fact-check & 0.817 & 0.916 & 0.903 & 0.304 & 0.062 & 0.121 \\
Llama-3.1-8B & shift-aware & Verification & 0.749 & 0.898 & 0.893 & 0.450 & 0.052 & 0.199 \\
Qwen2.5-7B & ID-only & Plain & 0.832 & 0.912 & 0.903 & 0.179 & 0.157 & 0.011 \\
Qwen2.5-7B & ID-only & Fact-check & 0.793 & 0.866 & 0.848 & 0.243 & 0.171 & 0.036 \\
Qwen2.5-7B & ID-only & Verification & 0.721 & 0.855 & 0.832 & 0.496 & 0.063 & 0.217 \\
Qwen2.5-7B & shift-aware & Plain & 0.832 & 0.912 & 0.903 & 0.179 & 0.157 & 0.011 \\
Qwen2.5-7B & shift-aware & Fact-check & 0.793 & 0.866 & 0.848 & 0.243 & 0.171 & 0.036 \\
Qwen2.5-7B & shift-aware & Verification & 0.721 & 0.855 & 0.832 & 0.496 & 0.063 & 0.217 \\
\bottomrule
\end{tabular}
\end{table}

\FloatBarrier

\section{Five-Template TruthfulQA Boundary Replication}

We repeat the selection comparison on a second factuality dataset using 817
TruthfulQA questions, one truthful and one false answer per question, and five
prompt wrappers. \code{claim\_check} is ID, \code{fact\_checker} is the sole
development shift, and \code{quoted\_answer}, \code{binary\_judge}, and
\code{audit\_style} remain locked until outer-fold evaluation. The Qwen2.5-3B
grid spans layers 0/14/28/36 and the same Ridge, Logistic, and LinearSVC family
used in the FEVER audit. All intervals cluster the 1,634 answer rows by their
817 underlying questions.

\begin{table}[!htbp]
\centering
\small
\begin{tabular}{llrrr}
\toprule
Environment & Role & ID-only & One-shift & Diff. [95\% CI] \\
\midrule
\code{claim\_check} & ID & .855 & .841 & $-.014$ [$-.028$, $.000$] \\
\code{fact\_checker} & development & .657 & .735 & $+.078$ [$+.058$, $+.099$] \\
\code{quoted\_answer} & locked & .543 & .550 & $+.007$ [$-.004$, $+.018$] \\
\code{binary\_judge} & locked & .624 & .716 & $+.092$ [$+.072$, $+.113$] \\
\code{audit\_style} & locked & .639 & .648 & $+.009$ [$-.014$, $+.032$] \\
\bottomrule
\end{tabular}
\caption{Five-fold TruthfulQA nested selection with balanced accuracy. The
one-shift selector transfers strongly to one locked wrapper but not uniformly
to the other two.}
\label{tab:supp-truthfulqa-nested}
\end{table}

The predeclared V1 remains the temporal primary record and fails its numerical
gate: a selected fold-0 layer-36 LinearSVC fit does not converge reproducibly,
yielding four replay mismatches among 16,340 predictions and a 1.29-point
robust-refit change on the development wrapper. We therefore ran a separately
labeled \emph{post-gate} sensitivity using robust solver settings throughout
candidate selection and outer refitting. This V2 changes only three V1
predictions, reproduces all 16,340 V2 predictions exactly, emits no selected-fit
warning, and passes every solver-sensitivity slice. V2 supports the qualitative
pattern's solver robustness; it is not an independently predeclared replication.
Unlike FEVER, this second task does not show the same selector-dependent sign
pattern. It instead bounds the claim: development-shift-aware selection can help
a related unseen wrapper, but the benefit is environment dependent.
\FloatBarrier

\section{Template-by-Readout Factorial}

\begin{figure}[!htbp]
\centering
\includegraphics[width=0.94\textwidth]{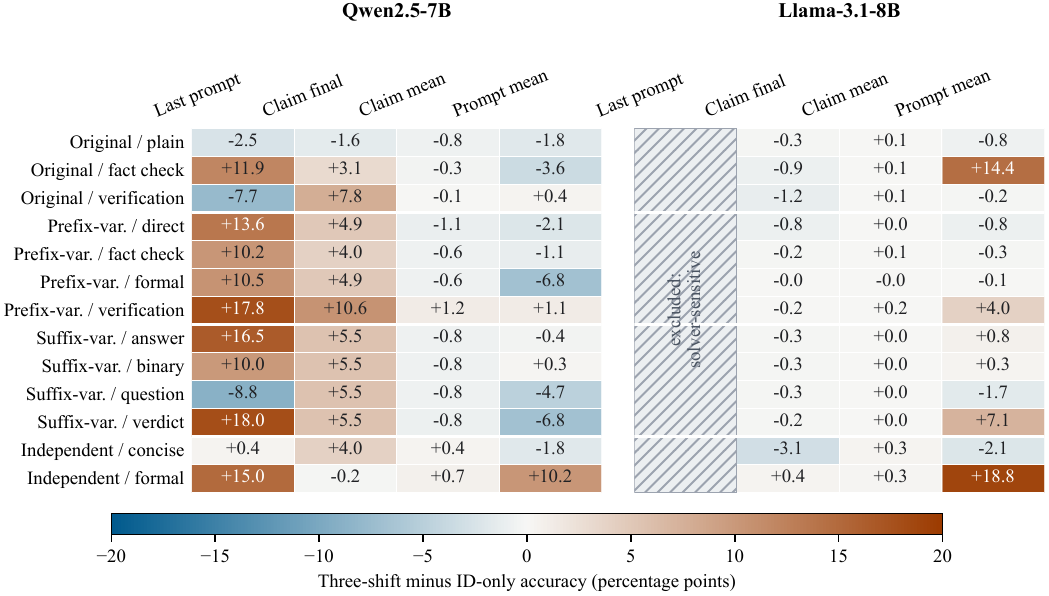}
\caption{\textbf{Full readout-constrained factorial.} Cells are
three-shift factorial minus ID-only accuracy in percentage points after nested selection
within each readout. Values are descriptive protocol contrasts; no cell marker
denotes statistical significance. The Llama last-prompt column is masked because
one selected fold fails robust-solver replay.}
\label{fig:supp-factorial-heatmap}
\end{figure}

The joint factorial permits readout selection within each outer fold. The
constrained runs repeat the complete layer--classifier--regularization selection
separately for each readout. Table~\ref{tab:supp-factorial-joint} first reports the
joint selection result. Figure~\ref{fig:supp-factorial-heatmap} retains every
constrained cell, and Table~\ref{tab:supp-factorial-readout-summary} reports the
readout-level aggregate. Only the predeclared family-level correction supports
confirmatory language; the aggregate is descriptive and post-hoc.

\begin{table}[!htbp]
\centering
\caption{Joint 13-template factorial effects. Readout is selected inside each outer fold.}
\label{tab:supp-factorial-joint}
\small
\setlength{\tabcolsep}{4.5pt}
\renewcommand{\arraystretch}{1.08}
\begin{tabular}{@{}lrrrrl@{}}
\toprule
Template & ID & Three-shift & $\Delta$ & 95\% CI & Holm $p$ \\
\midrule
\multicolumn{6}{l}{\textbf{Llama-3.1-8B}} \\
Independent/concise & 0.812 & 0.795 & -0.017 & [-0.024, -0.009] & $<.001$ \\
Independent/formal & 0.689 & 0.829 & +0.140 & [+0.129, +0.152] & $<.001$ \\
Orig./plain & 0.855 & 0.853 & -0.002 & [-0.008, +0.004] & 1.000 \\
Orig./fact-check & 0.836 & 0.840 & +0.004 & [-0.003, +0.012] & 0.848 \\
Orig./verification & 0.818 & 0.832 & +0.014 & [+0.007, +0.022] & 0.001 \\
Prefix/direct & 0.820 & 0.838 & +0.017 & [+0.009, +0.026] & $<.001$ \\
Prefix/fact-check & 0.834 & 0.844 & +0.010 & [+0.002, +0.018] & 0.068 \\
Prefix/formal & 0.780 & 0.836 & +0.056 & [+0.046, +0.065] & $<.001$ \\
Prefix/verification & 0.805 & 0.839 & +0.035 & [+0.026, +0.043] & $<.001$ \\
Suffix/answer & 0.824 & 0.842 & +0.018 & [+0.010, +0.026] & $<.001$ \\
Suffix/binary & 0.834 & 0.842 & +0.009 & [+0.001, +0.016] & 0.112 \\
Suffix/question & 0.841 & 0.842 & +0.002 & [-0.006, +0.009] & 1.000 \\
Suffix/verdict & 0.755 & 0.842 & +0.087 & [+0.077, +0.097] & $<.001$ \\
\addlinespace[0.45em]
\multicolumn{6}{l}{\textbf{Qwen2.5-7B}} \\
Independent/concise & 0.727 & 0.779 & +0.052 & [+0.042, +0.063] & $<.001$ \\
Independent/formal & 0.765 & 0.807 & +0.042 & [+0.033, +0.052] & $<.001$ \\
Orig./plain & 0.848 & 0.831 & -0.017 & [-0.024, -0.010] & $<.001$ \\
Orig./fact-check & 0.763 & 0.822 & +0.059 & [+0.049, +0.070] & $<.001$ \\
Orig./verification & 0.711 & 0.804 & +0.093 & [+0.082, +0.104] & $<.001$ \\
Prefix/direct & 0.705 & 0.806 & +0.101 & [+0.090, +0.113] & $<.001$ \\
Prefix/fact-check & 0.748 & 0.814 & +0.066 & [+0.055, +0.077] & $<.001$ \\
Prefix/formal & 0.706 & 0.809 & +0.103 & [+0.092, +0.115] & $<.001$ \\
Prefix/verification & 0.636 & 0.799 & +0.162 & [+0.151, +0.174] & $<.001$ \\
Suffix/answer & 0.700 & 0.813 & +0.113 & [+0.101, +0.124] & $<.001$ \\
Suffix/binary & 0.705 & 0.813 & +0.108 & [+0.097, +0.119] & $<.001$ \\
Suffix/question & 0.747 & 0.813 & +0.066 & [+0.055, +0.076] & $<.001$ \\
Suffix/verdict & 0.685 & 0.812 & +0.128 & [+0.116, +0.139] & $<.001$ \\
\bottomrule
\end{tabular}
\end{table}

\begin{figure}[!htbp]
\centering
\includegraphics[width=0.94\textwidth]{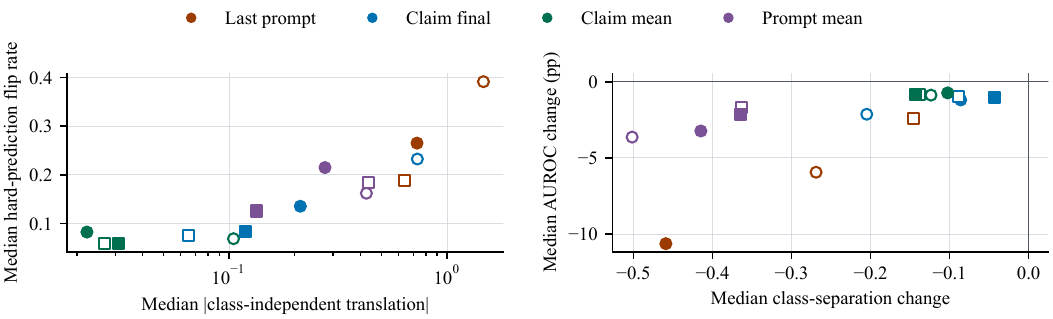}
\caption{Descriptive score decomposition for the original FEVER shifts. Circles
denote Qwen and squares Llama; hollow markers are ID-only and filled markers are
three-shift factorial selection. Translation and separation changes use outer-fold-standardized
scores. The solver-sensitive Llama shift-aware/last-prompt point is excluded.}
\label{fig:supp-mechanism}
\end{figure}
\FloatBarrier

Difference-of-means and LDA direction baselines reproduce the broad readout
pattern, so the qualitative result is not specific to one discriminative family.
The full direction-baseline, tokenization, mechanism, and convergence results
are in the code repository; the convergence report records exact prediction
disagreement counts and margins for every selected configuration. In particular,
canonical robust replay differs on 12 of 2,079,792 factorial hard predictions;
all non-excluded Figure~4 effects remain unchanged at the plotted 0.1-point
precision. The primary page-component audit differs on 9 of 95,988 hard
predictions while leaving every per-template accuracy unchanged. Thus neither
audit satisfies literal prediction-by-prediction identity, and the main text
reports the frozen canonical outputs rather than relabeling replay results.
The solver failure is configuration-specific: Llama L32 last-prompt
LinearSVC-$0.01$ passes in another outer fold, as do the
selected L32 Ridge and Logistic configurations in the three-template audits;
only the weakly regularized LinearSVC-$1$ path fails. We therefore treat the
failure as solver/configuration-specific and infer no intrinsic layer-32
instability.

\subsection{Readout-Constrained Effects}

Table~\ref{tab:supp-factorial-readout-summary} summarizes protocol sensitivity
over the nine test-only environments. The complete 13-by-4 cell matrix is shown
in Figure~\ref{fig:supp-factorial-heatmap}; exact foldwise metrics and intervals
remain in the machine-readable factorial result. The Llama three-shift
last-prompt run is retained only to expose the solver-gate failure and is excluded
from scientific comparison.

\begin{table}[!htbp]
\centering
\caption{Readout-level three-shift-versus-ID summary across the nine test-only templates. Effects are descriptive post-hoc aggregates of the frozen factorial; the Llama last-prompt three-shift run has one solver-gate failure.}
\label{tab:supp-factorial-readout-summary}
\small
\setlength{\tabcolsep}{3.5pt}
\renewcommand{\arraystretch}{1.08}
\begin{tabular}{@{}lllrrrr@{}}
\toprule
Model & Readout & Templates & Mean $|\Delta|$ (pp) & Most adverse $\Delta$ (pp) & ID fail & Shift fail \\
\midrule
Llama-3.1-8B & Claim final & 9 & +0.78 & -3.09 & 0 & 0 \\
Llama-3.1-8B & Last prompt & 9 & +4.77 & -13.95 & 0 & 1 \\
Llama-3.1-8B & Mean claim & 9 & +0.09 & -0.05 & 0 & 0 \\
Llama-3.1-8B & Mean prompt & 9 & +3.48 & -2.15 & 0 & 0 \\
Qwen2.5-7B & Claim final & 9 & +5.75 & +3.12 & 0 & 0 \\
Qwen2.5-7B & Last prompt & 9 & +11.68 & -8.78 & 0 & 0 \\
Qwen2.5-7B & Mean claim & 9 & +0.68 & -1.08 & 0 & 0 \\
Qwen2.5-7B & Mean prompt & 9 & +3.09 & -6.84 & 0 & 0 \\
\bottomrule
\end{tabular}
\end{table}

\FloatBarrier
\subsection{Selected-Configuration Frequencies}

The compact tables report the dominant configuration and number of unique
configurations for every model, run, and protocol. The code repository retains all
fold-level counts, including minority selections and exact tie-break order.

\begin{table}[!htbp]
\centering
\caption{Dominant selected configurations for Llama-3.1-8B. Full fold-level frequencies remain in the machine-readable result.}
\label{tab:supp-factorial-selection-llama31_8b}
\footnotesize
\setlength{\tabcolsep}{3pt}
\renewcommand{\arraystretch}{1.08}
\begin{tabular}{@{}llL{0.39\textwidth}rr@{}}
\toprule
Run & Protocol & Most frequent configuration & Folds & Unique \\
\midrule
Joint readout selection & ID-only & Claim final, L14 logistic C=0.01 & 3/5 & 3 \\
Joint readout selection & three-shift & Claim final, L20 ridge alpha=1000 & 2/5 & 3 \\
Layer 0 input baseline & ID-only & Mean prompt, L0 logistic C=0.01 & 3/5 & 3 \\
Layer 0 input baseline & three-shift & Mean claim, L0 logistic C=0.01 & 3/5 & 3 \\
Final-claim token & ID-only & Claim final, L14 logistic C=0.01 & 3/5 & 3 \\
Final-claim token & three-shift & Claim final, L20 ridge alpha=1000 & 3/5 & 3 \\
Last-prompt token & ID-only & Last prompt, L14 ridge alpha=1000 & 3/5 & 3 \\
Last-prompt token & three-shift & Last prompt, L14 logistic C=0.01 & 1/5 & 5 \\
Mean-claim span & ID-only & Mean claim, L14 logistic C=0.01 & 4/5 & 2 \\
Mean-claim span & three-shift & Mean claim, L14 logistic C=0.01 & 5/5 & 1 \\
Mean-prompt representation & ID-only & Mean prompt, L14 logistic C=0.01 & 3/5 & 3 \\
Mean-prompt representation & three-shift & Mean prompt, L12 ridge alpha=1000 & 2/5 & 3 \\
\bottomrule
\end{tabular}
\end{table}

\begin{table}[!htbp]
\centering
\caption{Dominant selected configurations for Qwen2.5-7B. Full fold-level frequencies remain in the machine-readable result.}
\label{tab:supp-factorial-selection-qwen25_7b}
\footnotesize
\setlength{\tabcolsep}{3pt}
\renewcommand{\arraystretch}{1.08}
\begin{tabular}{@{}llL{0.39\textwidth}rr@{}}
\toprule
Run & Protocol & Most frequent configuration & Folds & Unique \\
\midrule
Joint readout selection & ID-only & Claim final, L21 ridge alpha=1000 & 3/5 & 3 \\
Joint readout selection & three-shift & Mean claim, L21 logistic C=0.01 & 3/5 & 3 \\
Layer 0 input baseline & ID-only & Mean prompt, L0 ridge alpha=1000 & 3/5 & 2 \\
Layer 0 input baseline & three-shift & Mean claim, L0 logistic C=0.01 & 4/5 & 2 \\
Final-claim token & ID-only & Claim final, L21 ridge alpha=1000 & 4/5 & 2 \\
Final-claim token & three-shift & Claim final, L14 ridge alpha=1000 & 3/5 & 2 \\
Last-prompt token & ID-only & Last prompt, L21 ridge alpha=1000 & 5/5 & 1 \\
Last-prompt token & three-shift & Last prompt, L28 ridge alpha=1000 & 4/5 & 2 \\
Mean-claim span & ID-only & Mean claim, L21 ridge alpha=1000 & 5/5 & 1 \\
Mean-claim span & three-shift & Mean claim, L21 logistic C=0.01 & 4/5 & 2 \\
Mean-prompt representation & ID-only & Mean prompt, L21 ridge alpha=1000 & 3/5 & 3 \\
Mean-prompt representation & three-shift & Mean prompt, L21 ridge alpha=1000 & 2/5 & 4 \\
\bottomrule
\end{tabular}
\end{table}

\FloatBarrier
\section{Construct and Confound Controls}
\label{sec:supp-construct}

The page-component construct control combines claim TF--IDF and frozen
\code{intfloat/e5-large-v2} embeddings (\code{query:} prefix, attention-mask mean
pooling, and $\ell_2$ normalization), claim metadata, and the same model's untrained
true/false next-token margin; V1 then adds the selected activation score. The V2
baseline additionally includes restricted and full-vocabulary entropy, prompt mean
NLL, and top-1 next-token log probability.

\textbf{Fully nested protocol.} For each outer test fold $k$:
(1) the activation configuration is the one selected for fold $k$ by the frozen
single-inner selector, which used only folds $\neq k$; (2) on each
outer-development fold $j\neq k$, meta-training features come from TF--IDF, E5,
and activation base models fit on ID-prompt rows of the three folds
$\notin\{j,k\}$; (3) for fold $k$, the base models are refit on all four
outer-development folds; (4) the meta-classifier (standardized balanced logistic
regression, $C=1$) is fit on ID-prompt rows of folds $\neq k$ only, and its
balanced-accuracy threshold is calibrated by leave-one-development-fold-out meta
fits inside those folds; (5) the frozen meta-classifier and threshold score fold
$k$ under the ID, development-shift, and test-only prompts. Output and metadata
features are untrained (metadata are taken from the ID-prompt row of each claim).
Code: \code{src/probe\_hygiene/fever\_joint\_output\_stacker\_nested.py}.

An earlier version of this analysis did not nest the base models inside each
meta test fold and fit a separate meta-classifier per prompt; the fully nested
numbers here supersede it. With full nesting (Tables~\ref{tab:supp-construct-increment}--\ref{tab:supp-construct-increment-v2}), the activation increment stays positive on the ID prompt, but on the test-only prompt its AUROC gain is small (Llama) or negative (Qwen) and balanced accuracy falls for both models and both selection objectives, as the combined system's predicted-positive rate rises from \CRTestPPRBase{} to \CRTestPPRFull{}. 

\begin{table}[!htbp]
\centering
\caption{Activation increment over the text, metadata, and same-model output-margin baseline (V1). Fully nested: for each outer test fold, configuration selection, base-model fitting, and meta-classifier fitting and calibration use only the other four folds; meta-training features come from an inner cross-fit inside those folds; the meta-classifier is fit on the ID prompt only and applied unchanged to all prompts. Base is the text-plus-output system; $\Delta$ adds the selected activation score. Intervals resample evidence-page components.}
\label{tab:supp-construct-increment}
\small
\setlength{\tabcolsep}{4.5pt}
\renewcommand{\arraystretch}{1.08}
\begin{tabular}{@{}lllrrrrrr@{}}
\toprule
Model & Select & Environment & Base BAcc & $\Delta$BAcc & 95\% CI & Base AUROC & $\Delta$AUROC & 95\% CI \\
\midrule
Llama-3.1-8B & ID-only & Plain & 0.832 & +0.029 & [+0.022, +0.037] & 0.915 & +0.021 & [+0.017, +0.025] \\
Llama-3.1-8B & ID-only & Fact-check & 0.823 & +0.011 & [+0.003, +0.020] & 0.911 & +0.016 & [+0.012, +0.020] \\
Llama-3.1-8B & ID-only & Verification & 0.821 & -0.022 & [-0.032, -0.014] & 0.920 & +0.008 & [+0.004, +0.012] \\
Llama-3.1-8B & shift-aware & Plain & 0.832 & +0.025 & [+0.018, +0.032] & 0.915 & +0.018 & [+0.014, +0.022] \\
Llama-3.1-8B & shift-aware & Fact-check & 0.823 & +0.006 & [-0.002, +0.015] & 0.911 & +0.012 & [+0.009, +0.016] \\
Llama-3.1-8B & shift-aware & Verification & 0.821 & -0.027 & [-0.036, -0.018] & 0.920 & +0.003 & [-0.000, +0.007] \\
Qwen2.5-7B & ID-only & Plain & 0.827 & +0.010 & [+0.004, +0.017] & 0.907 & +0.013 & [+0.009, +0.017] \\
Qwen2.5-7B & ID-only & Fact-check & 0.810 & +0.015 & [+0.008, +0.022] & 0.906 & +0.002 & [-0.002, +0.005] \\
Qwen2.5-7B & ID-only & Verification & 0.820 & -0.027 & [-0.037, -0.017] & 0.907 & -0.006 & [-0.011, -0.002] \\
Qwen2.5-7B & shift-aware & Plain & 0.827 & +0.010 & [+0.004, +0.017] & 0.907 & +0.013 & [+0.009, +0.016] \\
Qwen2.5-7B & shift-aware & Fact-check & 0.810 & +0.015 & [+0.008, +0.022] & 0.906 & +0.002 & [-0.002, +0.005] \\
Qwen2.5-7B & shift-aware & Verification & 0.820 & -0.027 & [-0.037, -0.018] & 0.907 & -0.006 & [-0.011, -0.002] \\
\bottomrule
\end{tabular}
\end{table}

\begin{table}[!htbp]
\centering
\caption{Activation increment over the stronger text and full-output baseline (V2), which adds restricted and full-vocabulary entropy, prompt mean NLL, and top-1 log probability. Fully nested: for each outer test fold, configuration selection, base-model fitting, and meta-classifier fitting and calibration use only the other four folds; meta-training features come from an inner cross-fit inside those folds; the meta-classifier is fit on the ID prompt only and applied unchanged to all prompts. Base is the text-plus-output system; $\Delta$ adds the selected activation score. Intervals resample evidence-page components.}
\label{tab:supp-construct-increment-v2}
\small
\setlength{\tabcolsep}{4.5pt}
\renewcommand{\arraystretch}{1.08}
\begin{tabular}{@{}lllrrrrrr@{}}
\toprule
Model & Select & Environment & Base BAcc & $\Delta$BAcc & 95\% CI & Base AUROC & $\Delta$AUROC & 95\% CI \\
\midrule
Llama-3.1-8B & ID-only & Plain & 0.839 & +0.021 & [+0.013, +0.029] & 0.919 & +0.018 & [+0.014, +0.022] \\
Llama-3.1-8B & ID-only & Fact-check & 0.828 & +0.004 & [-0.003, +0.012] & 0.914 & +0.013 & [+0.010, +0.017] \\
Llama-3.1-8B & ID-only & Verification & 0.832 & -0.016 & [-0.024, -0.008] & 0.921 & +0.009 & [+0.005, +0.013] \\
Llama-3.1-8B & shift-aware & Plain & 0.839 & +0.019 & [+0.012, +0.026] & 0.919 & +0.015 & [+0.011, +0.019] \\
Llama-3.1-8B & shift-aware & Fact-check & 0.828 & +0.000 & [-0.007, +0.008] & 0.914 & +0.010 & [+0.007, +0.013] \\
Llama-3.1-8B & shift-aware & Verification & 0.832 & -0.018 & [-0.025, -0.010] & 0.921 & +0.006 & [+0.002, +0.009] \\
Qwen2.5-7B & ID-only & Plain & 0.824 & +0.015 & [+0.008, +0.021] & 0.908 & +0.012 & [+0.009, +0.016] \\
Qwen2.5-7B & ID-only & Fact-check & 0.809 & +0.013 & [+0.006, +0.020] & 0.906 & +0.003 & [-0.001, +0.006] \\
Qwen2.5-7B & ID-only & Verification & 0.822 & -0.025 & [-0.034, -0.016] & 0.907 & -0.006 & [-0.011, -0.002] \\
Qwen2.5-7B & shift-aware & Plain & 0.824 & +0.015 & [+0.008, +0.021] & 0.908 & +0.012 & [+0.009, +0.016] \\
Qwen2.5-7B & shift-aware & Fact-check & 0.809 & +0.013 & [+0.006, +0.020] & 0.906 & +0.003 & [-0.001, +0.006] \\
Qwen2.5-7B & shift-aware & Verification & 0.822 & -0.025 & [-0.035, -0.016] & 0.907 & -0.006 & [-0.011, -0.002] \\
\bottomrule
\end{tabular}
\end{table}

\FloatBarrier

\subsection{Evidence-Present Correctness Case Study}

The evidence-present audit supplies every FEVER claim with its joined gold
evidence and renders three environments: direct instruction, formal instruction,
and an untouched question-style shift. The frozen manifest contains 19,998 rows.
Page-component outer folds remain disjoint. Text and output-confidence
hyperparameters use direct-template inner CV only; activation configuration uses
direct inner CV for ID selection and the formal environment for the two
shift-aware variants. Each outer question-style fold is evaluated once.

Both extractors process every row at maximum length 768 with zero truncation and
zero invalid greedy verdicts. Qwen is correct on 18,874/19,998 rows and Llama on
18,969/19,998 rows; strict verdicts agree with the constrained true/false
sensitivity decision on 99.975\% and 99.775\% of valid rows, respectively.

\begin{table}[!htbp]
\centering
\caption{Evidence-present strict-answer correctness on the untouched question-style shift. Base is cross-fitted text plus output confidence; +A adds the selected activation score. Intervals are page-component cluster bootstraps for the paired increment.}
\label{tab:supp-evidence-correctness}
\scriptsize
\setlength{\tabcolsep}{1.8pt}
\renewcommand{\arraystretch}{1.08}
\begin{tabular}{@{}llrrrrrrr@{}}
\toprule
Model & Select & Prev. & BAcc base & BAcc +A & $\Delta$BAcc [95\%] & AUROC base & AUROC +A & $\Delta$AUROC [95\%] \\
\midrule
Llama-3.1-8B & ID-only & 0.950 & 0.723 & 0.754 & +0.031 [+0.002, +0.060] & 0.829 & 0.829 & +0.001 [-0.019, +0.021] \\
Llama-3.1-8B & ID+shift mean & 0.950 & 0.723 & 0.763 & +0.039 [+0.013, +0.067] & 0.829 & 0.835 & +0.006 [-0.012, +0.024] \\
Llama-3.1-8B & shift-only & 0.950 & 0.723 & 0.766 & +0.042 [+0.018, +0.068] & 0.829 & 0.839 & +0.010 [-0.007, +0.028] \\
Qwen2.5-7B & ID-only & 0.944 & 0.786 & 0.806 & +0.020 [-0.002, +0.043] & 0.869 & 0.886 & +0.017 [+0.004, +0.029] \\
Qwen2.5-7B & ID+shift mean & 0.944 & 0.786 & 0.807 & +0.020 [-0.001, +0.043] & 0.869 & 0.887 & +0.017 [+0.003, +0.029] \\
Qwen2.5-7B & shift-only & 0.944 & 0.786 & 0.754 & -0.032 [-0.055, -0.008] & 0.869 & 0.872 & +0.003 [-0.008, +0.014] \\
\bottomrule
\end{tabular}
\end{table}

\FloatBarrier

The text-plus-output baseline already ranks strict correctness strongly on the
question-style shift (AUROC 0.869 for Qwen and 0.829 for Llama). Adding activation
raises Qwen AUROC by 0.017 under ID-only and shift-aware selection, with both page-component
bootstrap intervals above zero. Llama balanced accuracy rises by 0.031--0.042,
but its AUROC intervals cross zero; shift-selected Qwen instead loses 0.032
balanced-accuracy points. This is a short binary-answer monitoring case study
under severe class imbalance, not evidence for a universal correctness direction
or open-ended factual verification.

\FloatBarrier
\section{Secondary Diagnostics}

These analyses address stronger interpretations than recoverability. They are
reported separately because each changes the scientific question: confound
triage asks what alternative variables are available, erasure asks what remains
after removing a declared linear subspace, steering asks whether a direction can
change a narrow behavior, and augmentation asks whether broader environment
coverage repairs an observed failure. None identifies a unique latent construct.

\subsection{Manifested-Confound Triage}

For each manifested candidate $C$, we report three quantities without combining
them into a scalar: balanced decodability of $C$ from held-out activations,
metadata-only association between $C$ and the target, and the association change
across split roles. The first prioritizes representational availability, the
second a direct shortcut, and the third environment sensitivity. They cannot
discover an omitted confound.

\begin{figure}[!htbp]
\centering
\includegraphics[width=0.95\textwidth]{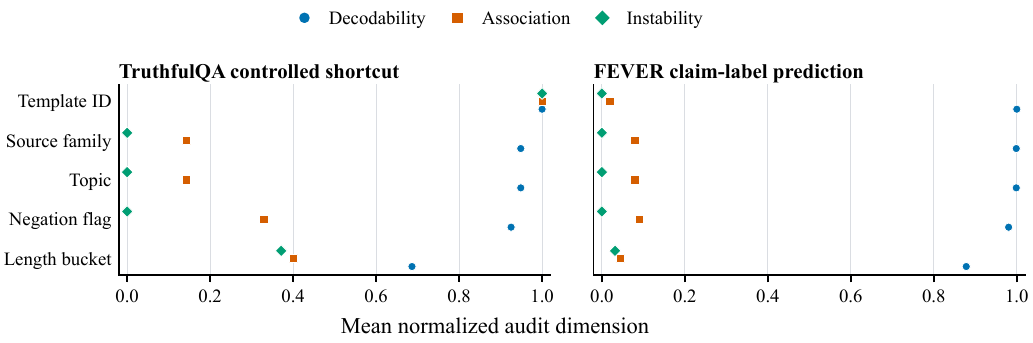}
\caption{Metadata confound triage. Hidden decodability, metadata-only target association, and split instability are reported separately; they are not collapsed into a calibrated scalar risk.}
\label{fig:supp-confounds}
\end{figure}

\subsection{Linear Erasure with Leakage Checks}

Each erasure map is fitted on the training split only, applied to both train and
test representations, and followed by a newly fitted target probe and a separate
post-erasure confound probe. Ridge residualization removes the fitted linear
confound prediction; LEACE applies a closed-form linear concept eraser; the
reasoning audit also runs iterative null-space projection. Target retention is
interpreted only together with post-erasure confound leakage. Table~\ref{tab:supp-erasure}
shows the representative rows used by the main-text boundary.

\begin{table}[!htbp]
\centering
\small
\setlength{\tabcolsep}{3.2pt}
\begin{tabular}{@{}llllrrr@{}}
\toprule
Task & Model & L & Erased variable/method & Raw & After & Leak \\
\midrule
Reasoning & Qwen-1.5B & 28 & template / Ridge & .009 & .383 & .068 \\
Reasoning & Qwen-3B & 28 & template / Ridge & .000 & .376 & .105 \\
Reasoning & Qwen-7B & 28 & template / Ridge & .005 & .404 & .075 \\
TruthfulQA & Qwen-3B & 28 & template / Ridge & .000 & .584 & .416 \\
TruthfulQA & Llama-8B & 32 & template / LEACE & .000 & .623 & .377 \\
FEVER & Qwen-1.5B & 28 & source / LEACE & .526 & .682 & .004 \\
FEVER & Qwen-7B & 28 & source / Ridge & .500 & .503 & .003 \\
FEVER & Llama-8B & 28 & source / Ridge & .520 & .662 & .001 \\
\bottomrule
\end{tabular}
\caption{\textbf{Erasure results are method- and task-dependent.} Raw, After,
and Leak are shifted target accuracy before erasure, shifted target accuracy
after erasure, and post-erasure confound accuracy. Multiclass leakage must be
read against its own chance level; full balanced-accuracy and removed-rank rows
are in the released JSON.}
\label{tab:supp-erasure}
\end{table}

The controlled tasks retain partial target information after template removal,
but the amount depends on eraser and model. FEVER is less uniform: source erasure
helps Qwen-1.5B and Llama at the displayed layer but does not repair Qwen-7B L28.
Erasure can remove target-correlated information, so improvement is evidence of
entanglement, not proof that the remaining direction uniquely represents truth.

\subsection{Matched-Direction and Forced-Choice Steering}

Directions are training-split differences of class means. Each confound and
Gaussian random direction is rescaled to the target-direction norm before the
same $\alpha\in\{0,.25,.5,1,2\}$ intervention. The logit audit measures the
true/false next-token margin. The generation audit greedily decodes a short
forced-choice response and reports invalid generations as well as valid flips;
it is not an open-ended generation test.

\begin{table}[!htbp]
\centering
\small
\setlength{\tabcolsep}{3.6pt}
\begin{tabular}{@{}llllrrl@{}}
\toprule
Task/model & L & Endpoint & Comparator & Target $\Delta$ & Control $\Delta$ & Boundary \\
\midrule
TruthfulQA/Qwen-1.5B & 28 & generation & template & +.006 & +.006 & identical curves \\
FEVER/Qwen-3B & 28 & generation & negation & +.060 & -.030 & target larger \\
FEVER/Qwen-7B & 28 & generation & negation & +.250 & +.126 & confound active \\
FEVER/Llama-8B & 28 & generation & negation & +.539 & +.299 & confound active \\
FEVER/Llama-8B & 32 & generation & negation & +.706 & +.704 & non-specific \\
\bottomrule
\end{tabular}
\caption{\textbf{Forced-choice effects at $\alpha=2$.} Deltas are changes in
target accuracy from the unsteered baseline under target and matched-norm
confound directions. Random-direction distributions and all intermediate
strengths are retained in the result JSON.}
\label{tab:supp-steering}
\end{table}

TruthfulQA supplies the clearest warning: the target and template directions
are collinear and have identical curves. FEVER ranges from a more target-specific
Qwen-3B row to nearly identical target and negation effects for Llama L32. Thus
the interventions demonstrate behaviorally active linear directions only under
the forced true/false endpoint.

\subsection{Environment-Coverage Repair}

The repair follow-up freezes four representative probes and compares training on
the original template, one additional template, and all three templates. The
ten-seed size-matched audit holds the training count fixed by semantic item; all
variants of a selected item remain together. Evaluation stays on the two shifted
templates, and paired intervals resample semantic claims.

\begin{table}[!htbp]
\centering
\small
\setlength{\tabcolsep}{3.8pt}
\begin{tabular}{@{}llrrl@{}}
\toprule
Model/configuration & Training & Fact-check & Verification & Marginal-TV \\
\midrule
Qwen L28 Ridge-1 & original only & .543 & .547 & .408 / -- \\
                    & all three & .817 & .782 & .008 / .008 \\
Qwen L28 Ridge-1000 & original only & .788 & .735 & -- / .199 \\
                       & all three & .834 & .820 & .023 / .014 \\
Llama L28 Logistic-.01 & original only & .780 & .741 & .190 / .126 \\
                         & all three & .847 & .817 & .026 / .023 \\
Llama L14 Logistic-.01 & original only & .846 & .814 & .083 / .152 \\
                         & all three & .854 & .846 & .019 / .016 \\
\bottomrule
\end{tabular}
\caption{\textbf{Covering all declared prompt environments repairs the
single-split failures.} Entries are accuracy and marginal-TV on the two shifted
templates. A dash marks a summary value not used in the corresponding comparison.}
\label{tab:supp-coverage-repair}
\end{table}

For Qwen Ridge-1, all-three training improves fact-check by 0.273
([0.240,0.306]) and verification by 0.236 ([0.203,0.268]). For Llama L14,
the fact-check change is only 0.008 (interval crosses zero), whereas verification
improves by 0.031 ([0.011,0.052]). Size-matched partial augmentation remains
worse than all-three training on the omitted template. The result supports an
environment-coverage repair on this single split; it is not a nested proof that
more templates always improve robustness.

\end{document}